%% file: main.tex
\documentclass[11pt]{article}
\usepackage[preprint]{acl}
\usepackage{times}
\usepackage{latexsym}
\usepackage[T1]{fontenc}
\usepackage[utf8]{inputenc}
\usepackage{microtype}
\usepackage{inconsolata}
\usepackage{graphicx}
\usepackage{amsmath}
\usepackage{amssymb}
\usepackage{amsthm}
\usepackage{booktabs}
\usepackage{multirow}
\usepackage{enumitem}
\usepackage{xspace}
\usepackage{xcolor}
\usepackage{colortbl}
\definecolor{oursbg}{HTML}{E8F0FB}
\definecolor{refgray}{HTML}{6E6E6E}
\definecolor{upgreen}{HTML}{18794E}
\definecolor{downred}{HTML}{B42318}
\newcommand{\dup}[1]{\textsubscript{\textcolor{upgreen}{#1}}}
\newcommand{\ddown}[1]{\textsubscript{\textcolor{downred}{#1}}}
\newcommand{\std}[1]{\textsubscript{\textcolor{refgray}{$\pm$#1}}}
\usepackage{algorithm}
\usepackage{algpseudocode}


\newtheorem{proposition}{Proposition}
\newtheorem{corollary}{Corollary}
\newtheorem{definition}{Definition}

\newcommand{\method}{SM-OPD\xspace}

\newcommand{\KL}{\mathrm{KL}}
\newcommand{\E}{\mathbb{E}}
\input{numbers.tex}

\title{\method: Style-Matched On-Policy Distillation by Steering the Teacher}

\author{
 \textbf{Mingxu Zhang\textsuperscript{1}},
 \textbf{Zhengye Fu\textsuperscript{2}},
 \textbf{Ying Sun\textsuperscript{3}\thanks{Corresponding authors.}},
\\
 \textbf{Haoran Xin\textsuperscript{1}},
 \textbf{Lujundong Li\textsuperscript{1}},
 \textbf{Dazhong Shen\textsuperscript{4}},
 \textbf{Hui Xiong\textsuperscript{1}\footnotemark[1]}
\\
 \textsuperscript{1}The Hong Kong University of Science and Technology (Guangzhou)
\\
 \textsuperscript{2}Huazhong University of Science and Technology
\\
 \textsuperscript{3}Sixty-third Research Institute, National University of Defense Technology
\\
 \textsuperscript{4}Nanjing University of Aeronautics and Astronautics
\\
 \small{\texttt{mzhang630@connect.hkust-gz.edu.cn}, \texttt{sunyinggilly@gmail.com}}
}

\begin{document}
\maketitle

\begin{abstract}
On-policy distillation (OPD) transfers reasoning ability from a large teacher to a small student by having the teacher score every token of the student's own solutions.
These scores judge how the student writes as well as what it derives, so a student whose teacher writes differently takes on the teacher's connectives and layout and can fall below its initial accuracy, also under existing OPD variants.
We propose \method (Style-Matched On-Policy Distillation), which steers the teacher toward the student's writing style with a direction estimated from content-matched rewrites.
The steered teacher can be used with any OPD loss in which the teacher scores the student's rollouts, and \method uses the Cal-OPD loss by default.
On two thinking-model pairs, the direction raises the six-benchmark mean of Cal-OPD by \nOneOursOverCal{} and \nTwoOursOverCal{} points, with a gain at every training seed, and on these pairs and a base-model pair \method outperforms every OPD baseline with the same teacher and recipe.
Steering also brings the teacher's style preferences closer to the student's, and on the thinking pairs the student's overall word use stays farther from the teacher's than under any baseline.
\end{abstract}

\section{Introduction}

On-policy distillation (OPD) trains a student on its own samples, with the teacher scoring every token \citep{agarwal2024onpolicy,gu2024minillm,lu2025onpolicy}, and has become a standard stage in the post-training of small reasoning models \citep{yang2025qwen3}.
These scores judge how the student writes as well as what it derives.
When the teacher and the student come from different post-training pipelines, recent studies report little or no gain from OPD, and sometimes a loss \citep{li2026rethinking,he2026calibrating,wang2026teachability}: in the results of \citet{he2026calibrating}, OPD lowers the mean accuracy on six math benchmarks of a Qwen3-4B student taught by Qwen3-30B-A3B-Thinking-2507 from \nTwoPubInit{} to \nTwoPubOpd{}, and Privileged-OPD \citep{kaur2026rethinking} to \nTwoPubPriv{}.

Existing methods fall into three families: \emph{token-filtering methods} select which part of the teacher's signal reaches the student \citep{wang2026teachability,jin2026entropy,he2026calibrating,wu2026lightning2}, \emph{reference-relative methods} change the reward \citep{yang2026learning,hou2026uniopd}, and \emph{context-augmented methods} condition the teacher on additional context such as a reference solution \citep{ye2026context,kaur2026rethinking}; recent work also traces part of the problem to stylistic tokens \citep{he2026calibrating,wu2026lightning2}.
A common limitation is that in all of them the teacher scores the student in its own style, so its stylistic preferences still reach the student.
In our thinking-model experiments, the student adopts the teacher's wording under every such method and ends below its initial accuracy.
What is missing is a teacher that judges the student's content and treats its style as its own.

Activation steering offers a way to build such a teacher, since adding a direction to a model's hidden states changes how it writes \citep{subramani2022latent,turner2023activation,rimsky2024steering,zou2023representation,konen2024style}.
Applying it to OPD is non-trivial: the direction must capture style without content, the steering must not weaken the teacher's reasoning, and the steered teacher must work with the losses of current OPD methods.

\begin{figure*}[t]
\centering
\includegraphics[width=\textwidth]{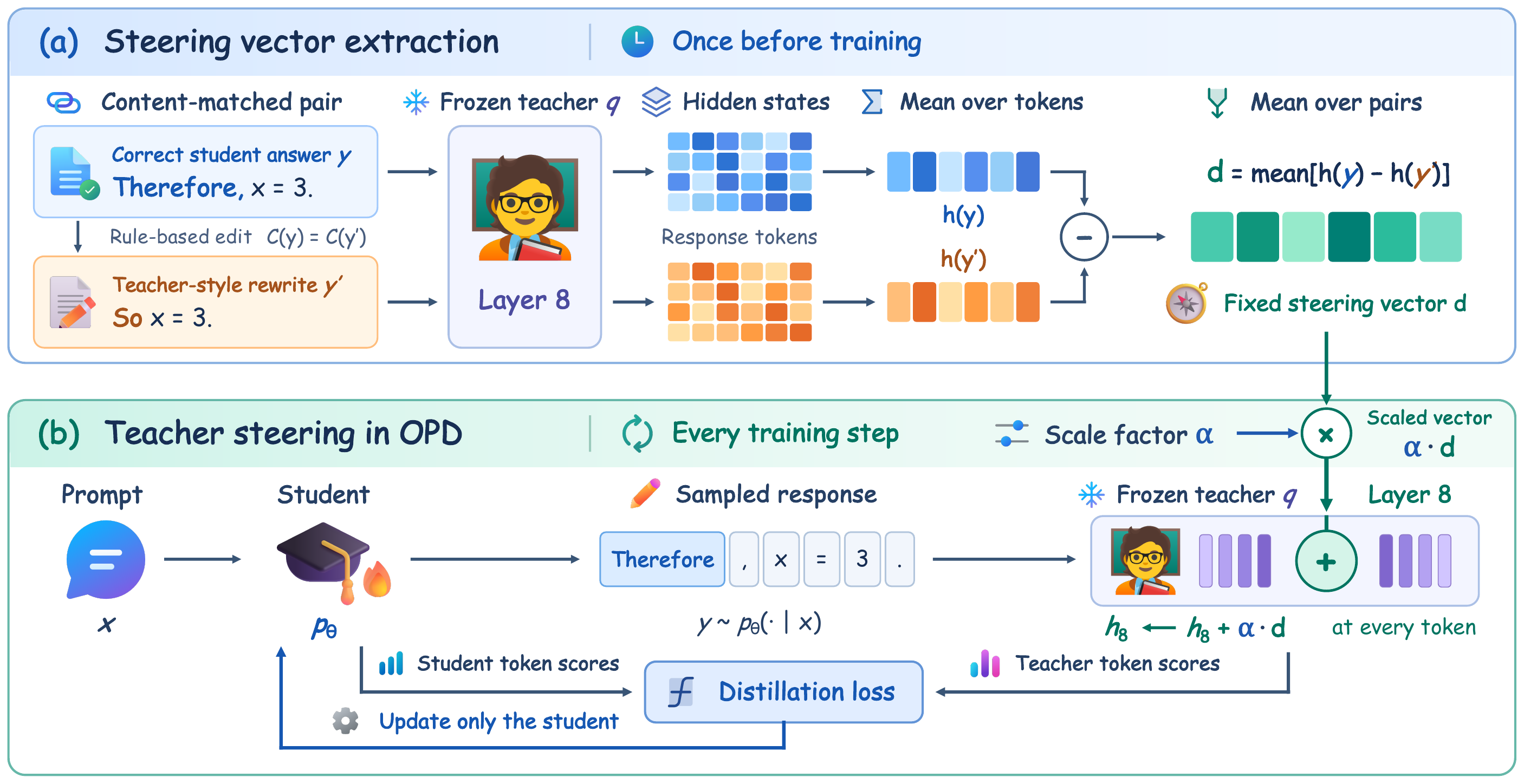}
\caption{Overview of \method. (a) Before training, the frozen teacher $q$ reads each correct student solution $y$ and its rule-based rewrite $y'$ in the teacher's style, $C(y)=C(y')$, and the steering vector $\mathbf{d}$ (Equation~\eqref{eq:direction}) is the mean over pairs of the difference of its token-averaged layer-8 states. (b) At every step, the teacher scores the student's response in each of the three Cal-OPD views with $\alpha\mathbf{d}$ added to its layer-8 hidden state at every token, and the distillation loss, by default Cal-OPD's, updates the student alone.}
\label{fig:overview}
\end{figure*}

To address these challenges, we propose \method (Style-Matched On-Policy Distillation), which operates in three stages (Figure~\ref{fig:overview}).
First, it rewrites the student's correct solutions into the teacher's style with their content unchanged.
Second, it estimates a style direction from the teacher's hidden states on these content-matched pairs.
Third, it adds this direction to the teacher during OPD, steering the teacher toward the student's style when it scores the rollouts.
The steered teacher works with any OPD loss built on these scores, and \method uses the Cal-OPD loss \citep{he2026calibrating} by default, since it calibrates a different part of the teacher's signal.
We show that the OPD objective splits exactly into content and style terms, and that, under conditions on its representation, the steered teacher estimates a style-matched teacher, which keeps the content term and gives zero advantage to style choices at initialization.

In summary, our contributions are:
\begin{itemize}[topsep=2pt,itemsep=1pt,parsep=0pt]
\item We propose \method, to our knowledge the first OPD method that matches the teacher's style to the student's inside the teacher's representation, by steering the teacher with a direction estimated from content-matched rewrites of the student's own solutions.
\item We split the OPD objective exactly into a content term and a style term, characterize the style-matched teacher, and give conditions under which the paired estimate of the direction is unbiased for the style shift.
\item We show across multiple settings that \method outperforms every OPD baseline with the same teacher and training recipe, that on a thinking-model pair the direction improves all seven OPD methods to which we add it, and that the student keeps more of its own writing style than under OPD.
\end{itemize}

\section{Related Work}

\paragraph{On-Policy Distillation.}
Knowledge distillation trains a student to match a teacher's output distribution \citep{hinton2015distilling,kim2016sequence}, and on-policy distillation moves training to the student's own samples under a choice of divergences \citep{agarwal2024onpolicy,gu2024minillm,ko2024distillm}; the common implementation scores only the sampled token \citep{lu2025onpolicy}.
Its success has been related to the overlap between the two models' top tokens \citep{li2026rethinking}, and \citet{armandpour2026unmasking} separate reasoning-critical teacher disagreements from stylistic ones.
Recent methods change the signal that reaches the student: TA-OPD, EOPD, and Cal-OPD select tokens by teachability, entropy, and a band estimated from verifier prompts \citep{wang2026teachability,jin2026entropy,he2026calibrating}, Lightning OPD 2.0 subtracts a predicted style bias \citep{wu2026lightning2}, ExOPD, OPD$^2$, and Uni-OPD change the reward \citep{yang2026learning,heo2026delta,hou2026uniopd}, and privileged-context methods show the teacher additional context such as a reference solution \citep{ye2026context,kaur2026rethinking}.

\paragraph{Style and Capability in Imitation.}
Imitating a stronger model's outputs copies its style while closing little of its capability gap \citep{gudibande2024false}, alignment of base models has been described as mostly learning style and format \citep{zhou2023lima}, and aligned and base models differ mainly on stylistic tokens \citep{lin2024unlocking}.
\citet{blank2026subliminal} show that fine-tuning on a steered teacher's outputs gives the student a direction aligned with the teacher's steering vector.

\paragraph{Activation Steering.}
Steering adds a direction to a model's hidden states at inference time: a latent vector extracted by optimization \citep{subramani2022latent}, the difference of activations on a contrastive prompt pair \citep{turner2023activation} or on contrastive completions \citep{rimsky2024steering}, directions read from representations \citep{zou2023representation,li2023inference}, and conditional \citep{lee2025cast}, ridge-regularized \citep{zhang2026ridgesteer}, and sparse latent steering \citep{zhang2026slim}.
Style vectors steer the sentiment, emotion, and writing style of generations \citep{konen2024style}, and single directions control reasoning behaviors of thinking models such as backtracking and re-checking \citep{venhoff2025understanding,chen2025seal}.
Recent on-policy self-distillation methods steer a copy of the student toward correct or reflective reasoning \citep{lu2026activation,chen2026steering}; to our knowledge, no prior OPD work steers a separate teacher toward the student's style.

\section{Preliminaries}
\label{sec:prelim}

\paragraph{On-policy distillation.}
A prompt $x$ is fixed and omitted from the notation.
A response $y=(y_1,\ldots,y_n)$ has at most $n_{\max}$ tokens, the training cap.
The student $p_\theta$ is initialized at $p_0=p_{\theta_0}$, and the teacher is $q$; all have full support.
OPD minimizes the reverse KL divergence
\begin{align}
\mathcal{L}(\theta;q)&=\KL(p_\theta\,\|\,q)\nonumber\\
&=\E_{y\sim p_\theta}\big[\log p_\theta(y)-\log q(y)\big].
\label{eq:opd}
\end{align}
The common estimator samples $y\sim p_\theta$ and assigns each token the advantage
\begin{equation}
A_t=\log q(y_t\mid y_{<t})-\log p_\theta(y_t\mid y_{<t}),
\label{eq:k1}
\end{equation}
used without reward-to-go in a policy-gradient loss, which we refer to as the \emph{k1} loss.

\paragraph{Content and style.}
A content map $C$ sends a response to its content $c=C(y)$: its words, formulas, and final answer, with layout, labels, and markup removed, and with style variants of one word mapped to one form.
For a distribution $p$ over responses, $p_C=p\circ C^{-1}$ is its content marginal and $p(\cdot\mid c)$ its distribution over responses with content $c$.
Correctness is a function of content, $r(y)=\tilde r(C(y))$, so the accuracy $\E_{c\sim p_C}\tilde r(c)$ of a student depends on $p_C$ alone.

\section{Method}
\label{sec:method}

\subsection{Style Learning in OPD}
\label{sec:phenomenon}

The advantage of Equation~\eqref{eq:k1} compares how likely the teacher and the student are to write each sampled token, and it leaves out why they differ.
The teacher may give a token a low probability because the step it belongs to is wrong, or because the teacher would write the same step in other words.
Two models from different post-training pipelines differ in both respects, so the student is penalized for its own connectives and layout in the same form as for an error, and OPD trains it to give up both.

The student then copies the teacher's whole way of writing a solution.
On the thinking pairs it replaces its own connectives with the teacher's and writes longer thinking that more often runs past the token budget (Appendix~\ref{app:phenomenon}), and on the base pair it adopts the teacher's step-by-step layout (\S\ref{sec:retention}).
Few tokens suffice: on the first thinking pair the style tokens are 1.1\% of the student's tokens and carry 5.5\% of the summed $|A_t|$ at the first step.
The student ends less accurate than it started under a far stronger teacher, on all six benchmarks of the thinking pairs (Table~\ref{tab:main}) and on MATH-500 on the base (Table~\ref{tab:base}) and cross-family pairs (Appendix~\ref{app:xfam}).

The problem thus lies in the teacher's score itself, where what is written and how it is written are already mixed.
Selecting tokens or changing the reward acts on this score after the mixing; we change the teacher that produces it, so that the disagreement left for the student to learn from is about content.
The next subsection makes this separation precise in terms of the OPD objective.

\subsection{The Style-Matched Teacher}
\label{sec:smteacher}

For any content map $C$, the KL chain rule gives
\begin{align}
\mathcal{L}(\theta;q)&=\underbrace{\KL(p_{\theta,C}\,\|\,q_C)}_{F(\theta):\ \text{content}}\nonumber\\
&\quad+\underbrace{\E_{c\sim p_{\theta,C}}\KL\big(p_\theta(\cdot\mid c)\,\|\,q(\cdot\mid c)\big)}_{W(\theta;q):\ \text{style}}.
\label{eq:split}
\end{align}
The content term $F$ measures how far the content of the student's solutions is from the teacher's, and the style term $W$ measures how differently the two write the same content.
Accuracy depends on the content marginal $p_{\theta,C}$ alone, so lowering $W$ at a fixed content marginal teaches the student the teacher's style and leaves its accuracy unchanged.
The OPD gradient $\nabla F+\nabla W$ nevertheless includes both terms with unit coefficients (Proposition~\ref{prop:gradsplit} in Appendix~\ref{app:further}).
We therefore look for a teacher that keeps $F$ and whose style is already the student's.

\begin{definition}[Style-Matched Teacher]
The style-matched teacher is $q^*(y)=q_C(C(y))\,p_0(y\mid C(y))$: the teacher's content marginal with the initial student's style given the content.
\end{definition}

\begin{proposition}[Objective and Advantage under $q^*$]
\label{prop:objective}
(i) $\mathcal{L}(\theta;q^*)=F(\theta)+W(\theta;p_0)$, and $q^*$ is the only teacher with content marginal $q_C$ whose style term vanishes at $\theta_0$.
(ii) At $\theta_0$, $\log q^*(y)-\log p_{\theta_0}(y)=A_C(C(y))$ for every $y$, where $A_C(c)=\log q_C(c)-\log p_{0,C}(c)$.
\end{proposition}

The style-matched teacher thus keeps the content term of plain OPD and turns the pull toward the teacher's style into an anchor to the student's own.
Under $q^*$ the first update on the summed objective descends the content term alone, and if style choices do not predict the content that follows, tokens that add no content have zero advantage at $\theta_0$ (Propositions~\ref{prop:descent} and~\ref{prop:token} in Appendix~\ref{app:further}).

\subsection{Stages 1--2: A Content-Matched Style Direction}
\label{sec:direction}

The style-matched teacher $q^*$ needs the teacher's content marginal, which has no closed form, so \method approximates $q^*$ by steering the teacher (Figure~\ref{fig:overview}).
The idea is to show the teacher the same solution written in two ways, once in the student's style and once in its own.
The content is the same, so the teacher's hidden states on the two differ by a direction of style, and adding it moves the teacher toward the student's style.

\paragraph{Stage 1: content-matched rewrites.}
We take correct solutions $y_i$ written by the student and rewrite each into the teacher's style with a few rules.
The rules come from comparing the two models' solutions to the same problems: we look for expressions that the student uses often and the teacher rarely, and for which the teacher has its own expression in the same role.
On the thinking pairs these are connectives.
The student draws a conclusion with \emph{Therefore}, \emph{Thus}, or \emph{Hence}, turns with \emph{However}, and opens a step with \emph{Let me}, where the teacher writes \emph{So}, \emph{But}, and \emph{Let's}; the rules replace each by its counterpart.
Such function words reflect the habit of the writer and vary little with the topic, which is why stylometry uses them to tell authors apart \citep{mosteller1963inference,burrows2002delta}, and exchanging two words with the same role leaves the reasoning step as written.
Words that belong to the reasoning itself, such as the re-checking \emph{Wait}, are kept.
On the base pair the two models differ in layout, and the rules turn the student's paragraphs into the teacher's one-line ``Step $N$:'' steps, with markup removed and displayed equations made inline.
A rewrite $y'_i$ is kept only if, with these edits undone on both sides, its words and formulas equal the original's exactly, so $C(y'_i)=C(y_i)$ by construction (Appendix~\ref{app:rewrite}).

\paragraph{Stage 2: the style direction.}
Let $h(y)$ be the teacher's layer-$L$ hidden state averaged over the tokens of a response $y$, read in the same prompt and view as in training.
The direction is the mean difference over the $N$ pairs,
\begin{equation}
\mathbf{d}=\frac{1}{N}\sum_{i=1}^N\big[h(y_i)-h(y'_i)\big].
\label{eq:direction}
\end{equation}

The analysis rests on two assumptions, stated formally in Appendix~\ref{app:proofs}.
\textbf{A1}: $h(y)$ is the sum of a content part, a style part, and zero-mean noise, and the style part has mean $\mu_S$ on the student's solutions and $\mu_T$ on the teacher's and on the rewrites (\textbf{R}), whatever the prompt and the content.
\textbf{A2}: adding the style shift $\delta=\mu_S-\mu_T$ to the teacher's hidden states at some scale $\alpha^*>0$ turns it into $q^*$.

\begin{proposition}[Paired Estimator of the Style Shift]
\label{prop:estimator}
(i) Under A1 and R, $\E[\mathbf{d}]=\delta$, and $\mathbf{d}$ has no content variance.
(ii) The mean-state difference between independent student and teacher solution sets is biased by the difference between their mean content parts.
(iii) Under A1, R, and A2, the teacher steered by $\alpha^*\mathbf{d}$ converges to $q^*$ as $N$ grows.
\end{proposition}

The pairing removes the content: a student's and a teacher's solution to one problem also differ in length, steps, and correctness-linked behavior, and a set difference carries all of it into the direction (\S\ref{sec:ablation} tests this; \S\ref{sec:analysis} examines A2).

\subsection{Stage 3: Steering the Teacher during Distillation}
\label{sec:steer}

During training, the teacher scores every rollout with $\alpha\mathbf{d}$ added to its layer-$L$ hidden states at every position, prompt and response.
We write $q_{\alpha\mathbf{d}}$ for this steered teacher.
It takes the place of $q$ wherever an OPD loss uses the teacher's probabilities, and the student and the form of the loss stay the same, so steering applies to any OPD loss in which the teacher scores the student's rollouts.
With the k1 loss, for example, Equation~\eqref{eq:k1} becomes
\begin{equation}
A_t=\log q_{\alpha\mathbf{d}}(y_t\mid y_{<t})-\log p_\theta(y_t\mid y_{<t}).
\label{eq:steered}
\end{equation}
When the steered teacher equals $q^*$, these advantages sum over a response to its content advantage $A_C(C(y))$ at $\theta_0$ (Proposition~\ref{prop:objective}).

A2 leaves $\alpha^*$ unknown, so we set $\alpha$ through the ratio $r=\alpha\|\mathbf{d}\|/\|\bar{\mathbf{h}}_T\|$, where $\bar{\mathbf{h}}_T$ is the teacher's mean layer-$L$ state on its own solutions, and choose $r$ before training from the steered teacher's scores on student samples (Appendix~\ref{app:rewrite}).

By default, \method uses the Cal-OPD loss \citep{he2026calibrating}, which scores each token in three views of the teacher, the plain prompt and two prompts with a verifier sentence, and gives zero advantage inside a band that widens with the difference between them (Appendix~\ref{app:further}).
The two are complementary: Cal-OPD calibrates the part of the teacher's signal that a verifier prompt moves, and steering, applied in all three views, matches the style that this loss alone still trains outside its band (Corollary~\ref{cor:calplain}, Proposition~\ref{prop:calsm}).
Algorithm~\ref{alg:smopd} lists all steps; \S\ref{sec:ablation} and Appendix~\ref{app:plugin} report other losses.

\section{Experiments}
\label{sec:experiments}

In this section, we aim to answer the following research questions: \textbf{RQ1}: Does steering the teacher improve OPD (\S\ref{sec:main})? \textbf{RQ2}: Does \method generalize across teacher--student pairs (\S\ref{sec:base})? \textbf{RQ3}: Does the student keep its own style under \method (\S\ref{sec:retention})? \textbf{RQ4}: Do the design decisions of \method account for these results (\S\ref{sec:ablation} and \S\ref{sec:analysis})?

\begin{table*}[t]
\centering
\footnotesize
\setlength{\tabcolsep}{2.3pt}
\input{tables/tab_main_think.tex} 
\caption{Results on the thinking pairs. Avg.\ is the six-benchmark mean. Among the distilled students, \textbf{bold} marks the best and \underline{underline} the second best in each column; the subscript gives the change from Cal-OPD, which is \method without the direction. Ther.\ and But count \emph{Therefore/Thus/Hence} and \emph{But} per 10K characters of the MATH-500 responses; the gray rows give the teacher's and the initial student's rates. Trained rows are means over seeds 42, 123, and 456 (Appendix~\ref{app:seeds}).}
\label{tab:main}
\end{table*}

\subsection{Setup}
\label{sec:setup}

\paragraph{Teacher--student pairs.}
We use the two configurations of \citet{he2026calibrating}: Qwen3-4B-Thinking-2507 $\rightarrow$ Qwen3-1.7B and Qwen3-30B-A3B-Thinking-2507 $\rightarrow$ Qwen3-4B, both in thinking mode \citep{yang2025qwen3}, and a base-model pair, Qwen3-4B-Base $\rightarrow$ Qwen3-0.6B-Base, with Qwen3-8B-Base as a second teacher.

\paragraph{Training.}
All methods are trained with the OPD trainer of verl \citep{sheng2025hybridflow} and no task reward.
The thinking pairs train on the 14{,}050 English prompts of the deduplicated DAPO-Math-17K \citep{yu2025dapo} with Cal-OPD's system prompt, 256 rollouts per step, 16{,}384-token responses, learning rate $10^{-6}$, and a 100-step cosine schedule evaluated at step 50.
The base pair trains on the 6{,}996 MATH training problems \citep{hendrycks2021math} outside a 500-problem development set, 128 rollouts per step, learning rate $10^{-5}$, for two epochs (108 steps).
On every pair the teacher is steered at layer $L=8$, with $r=0.245$ on the thinking pairs and $r=0.54$ on the base pair (Appendix~\ref{app:rewrite}).
Appendix~\ref{app:training} gives every other hyperparameter of the two recipes.

\paragraph{Evaluation.}
Thinking students are evaluated with avg@16 at temperature 0.6, top-$p$ 0.95, and 20{,}480 tokens on MATH-500 \citep{lightman2024verify}, AIME24, AIME25, AMC23, AIME26, and HMMT26 (February 2026), the six benchmarks of \citet{he2026calibrating}; Avg.\ is their mean.
Base students are evaluated with avg@8 at temperature 1 on MATH-500, GSM8K \citep{cobbe2021gsm8k}, Minerva Math \citep{lewkowycz2022minerva}, OlympiadBench \citep{he2024olympiadbench}, and AMC23, and greedily on MATH-500.
Every trained thinking-pair row reports the mean over training seeds 42, 123, and 456, which set the prompt order; the initial students and the teachers are evaluated once.

\paragraph{Baselines.}
On the thinking pairs we compare with OPD \citep{agarwal2024onpolicy}, TA-OPD \citep{wang2026teachability}, Lightning OPD 2.0 \citep{wu2026lightning2} (first pair), ExOPD \citep{yang2026learning}, EOPD \citep{jin2026entropy}, Uni-OPD \citep{hou2026uniopd}, Privileged-OPD \citep{ye2026context,kaur2026rethinking}, and Cal-OPD \citep{he2026calibrating}, all trained in the same framework and layout.
On the base pair we add Mix Distillation \citep{li2025small}, an exemplar prompt that shows the teacher in-context solutions of the student \citep{brown2020language}, and cold-start SFT before OPD \citep{guo2025deepseekr1}.
Cal-OPD is \method without the direction, with the same loss, data, schedule, seeds, and evaluation.
Our evaluation and training loop reproduce the initial-student, teacher, and Privileged-OPD numbers that \citet{he2026calibrating} report, and the other trained baselines score 3 to 12 points below their published numbers; Appendix~\ref{app:baselines} compares the two recipes and lists our checks.
We measure steering by paired comparisons within our recipe.

\begin{table*}[t]
\centering
\footnotesize
\setlength{\tabcolsep}{3.5pt}
\input{tables/tab_base.tex} 
\caption{Results on the base pair, Qwen3-4B-Base $\rightarrow$ Qwen3-0.6B-Base. Sampling uses temperature 1. Among the trained students, \textbf{bold} marks the best and \underline{underline} the second best in each column; the subscript gives the change from Cal-OPD on MATH-500.}
\label{tab:base}
\end{table*}

\subsection{Main Results}
\label{sec:main}

To answer RQ1, we first compare \method with Cal-OPD, which has the same loss and the plain teacher (Table~\ref{tab:main}).
The direction raises the six-benchmark mean from \nOneCalAvg{} to \nOneOursAvg{} on Qwen3-4B-Thinking-2507 $\rightarrow$ Qwen3-1.7B and from \nTwoCalAvg{} to \nTwoOursAvg{} on Qwen3-30B-A3B-Thinking-2507 $\rightarrow$ Qwen3-4B, with a gain at each of the three seeds on both pairs (Appendix~\ref{app:seeds}).
All six benchmarks rise on the first pair and five of the six on the second, where AIME24 rises from \nTwoCalAime{} to \nTwoOursAime{}.
With 38{,}912 tokens at seed 42, the direction raises Cal-OPD's mean over the four AIME and HMMT benchmarks from \nOneLongCal{} to \nOneLongOurs{} and from \nTwoLongCal{} to \nTwoLongOurs{}, above OPD and the initial student (Appendix~\ref{app:phenomenon}).
A second set of runs on the first pair gives the same order (Appendix~\ref{app:second}), and Appendix~\ref{app:general} reports ability outside mathematics.

\method also has the highest mean of all OPD variants on both pairs, \nOneOursOverOpd{} and \nTwoOursOverOpd{} points above OPD and \nOneOursOverBest{} and \nTwoOursOverBest{} above the strongest baseline, Privileged-OPD; on the first pair it alone exceeds the initial student.

\method uses the Cal-OPD loss because this loss calibrates the part of the teacher's signal that a verifier prompt moves, which complements steering (\S\ref{sec:steer}); the same direction also adapts to other OPD losses.
On the first pair, at the same layer and strength, it raises plain OPD, which uses the k1 loss, from \nOneOpdAvg{} to \nAblKoneAvg{} (\S\ref{sec:ablation}), and at seed 42 it raises TA-OPD, ExOPD, EOPD, Uni-OPD, and Privileged-OPD by \nPlugGainMin{} to \nPlugGainMax{} points (Appendix~\ref{app:plugin}).
Together with Cal-OPD, all seven OPD methods improve with the direction, and the Cal-OPD loss gives the highest mean on this pair.

\subsection{Generalization across Pairs}
\label{sec:base}

To answer RQ2, we apply the same three stages, with rewrite rules written for each pair, to pairs that differ from the first thinking pair in scale, model type, and kind of style.
On the second thinking pair, with a mixture-of-experts teacher and a 4B student, \method leads every baseline as well (Table~\ref{tab:main}).
Table~\ref{tab:base} reports the base pair, where both models are base models and the teacher's style is a layout.
\method reaches \nBaseOurs{} on MATH-500, against \nBaseOpd{} for OPD.
The strongest baseline with the same teacher, the exemplar prompt, reaches \nBaseBest{}, so \method leads by \nBaseOursOverBest{} points; it also leads on GSM8K, Minerva Math, OlympiadBench, and greedy MATH-500.
With the larger Qwen3-8B-Base teacher, \method reaches \nBaseOursEight{} against \nBaseOpdEight{} for OPD (Appendix~\ref{app:base}).
The baselines run over three seeds reach at most 33.3 (Appendix~\ref{app:baseseeds}).

\begin{table}[t]
\centering
\footnotesize
\setlength{\tabcolsep}{4pt}
\input{tables/tab_ablation.tex} 
\caption{Ablation on Qwen3-4B-Thinking-2507 $\rightarrow$ Qwen3-1.7B. Each block changes one design decision of \method with everything else fixed. Avg4 is the mean over MATH-500, AIME24, AIME25, and AMC23, Avg.\ the six-benchmark mean; the subscript gives the change from \method; Ther.\ counts \emph{Therefore/Thus/Hence} per 10K characters of the MATH-500 responses. Means over seeds 42, 123, and 456; Appendix~\ref{app:seeds} gives the rows at each seed.}
\label{tab:ablation}
\end{table}

\subsection{Style Retention}
\label{sec:retention}

To answer RQ3, we examine the student's wording, length, and layout.
At the first step the direction narrows the teacher's advantage gap between \emph{Therefore} and \emph{So} from 1.50 to 0.51 nats and between \emph{However} and \emph{But} from 1.34 to 0.00 nats, and the student keeps these connectives; it moves from \emph{Let me} to \emph{Let's} all the same.
Every baseline leaves the student near the teacher's rate of \emph{Therefore/Thus/Hence}, at most \nOneBaseThrMax{} and \nTwoBaseThrMax{} per 10K characters on the two pairs (teachers \nOneTeachThr{} and \nTwoTeachThr{}, initial students \nOneInitThr{} and \nTwoInitThr{}); \method keeps \nOneOursThr{} and \nTwoOursThr{}, and more of the student's \emph{But} than any baseline (Table~\ref{tab:main}).
Over the 150 most frequent words that no rule edits, Burrows' Delta \citep{burrows2002delta} places the student the farthest from the teacher of all trained students on both pairs, at \nOneDeltaOurs{} and \nTwoDeltaOurs{} against at most \nOneDeltaBest{} and \nTwoDeltaBest{} (Appendix~\ref{app:delta}).
The student also lengthens its thinking less than under OPD: on AIME24, \nOneOursFin{}\% of its responses finish within the budget on the first pair and \nTwoOursFin{}\% on the second (initial student \nOneInitFin{}\% and \nTwoInitFin{}\%, OPD \nOneOpdFin{}\% and \nTwoOpdFin{}\%, Cal-OPD \nOneCalFin{}\% and \nTwoCalFin{}\%), and a response that does not finish carries no answer.
On the base pair the student keeps its own layout: its first MATH-500 sample per problem has no ``Step $N$:'' step (initial student \nBaseInitStepFirst{}, OPD \nBaseOpdStepFirst{}) and \nBaseOursDispFirst{} displayed equations (initial student \nBaseInitDispFirst{}, OPD \nBaseOpdDispFirst{}) per 10K characters.

\subsection{Ablation Study}
\label{sec:ablation}

To answer RQ4, Table~\ref{tab:ablation} varies the direction, the steering, the loss, and the strength in turn.

\paragraph{Direction.}
The first block keeps the loss and the strength ratio and changes only the direction.
Without a direction the setting is Cal-OPD (\nOneCalAvg{}).
The whole-trace direction, the teacher's mean activation on the student's correct solutions minus that on its own correct solutions of the same problems, lowers the mean to \nAblFullAvg{}, below Cal-OPD: a set difference also carries what the two models write differently beyond style, and the student learns from a teacher shifted in content.
A norm-matched random direction reaches \nAblRandAvg{}, between Cal-OPD and \method (\nOneOursAvg{}), and it leaves the student's wording where Cal-OPD leaves it (\nAblRandThr{} against \nOneCalThr{}): the student's connectives are kept only by the content-matched direction (\nOneOursThr{}).
Directions that change the teacher's reasoning, such as SEAL's re-checking direction \citep{chen2025seal}, also leave the student with the teacher's connectives and stay below \method in a second set of runs on the first pair with the same recipe (Appendix~\ref{app:second}).

\paragraph{Alternatives to steering.}
Two simpler ways to remove the style terms change the teacher's prompt or the loss.
An instruction in the teacher's system prompt to write \emph{Let me}, \emph{Therefore,} and \emph{However,} barely changes how the teacher scores the student's wording (mean k1 on \emph{Therefore} $-2.29\rightarrow-2.09$, against $-1.34$ under the direction), and the student ends with the teacher's wording (\nAblInstrThr{}).
Masking the advantage on the tokens that the rewrite rules change keeps the wording (\nAblMaskThr{}) and reaches \nAblMaskAvg{}.
The mask removes the masked tokens' content terms with their style terms and leaves the style terms elsewhere (Corollary~\ref{cor:mask} in Appendix~\ref{app:further}).

\paragraph{Loss.}
With the k1 loss the direction raises OPD from \nOneOpdAvg{} to \nAblKoneAvg{} and keeps the student's wording (\nAblKoneThr{}), and the Cal-OPD loss adds a further gain (\nOneOursAvg{}).
On the base pair the direction with the k1 loss raises MATH-500 from \nBaseOpd{} to \nBaseKone{} and from \nBaseOpdEight{} to \nBaseKoneEight{} with the two base teachers, above the Cal-OPD loss (Appendix~\ref{app:base}).

\paragraph{Strength.}
The last block changes only the strength ratio $r$ of \S\ref{sec:steer}, the norm of the added vector relative to the teacher's mean hidden state, to about half and twice its value.
All three strengths consistently improve on Cal-OPD (\nOneCalAvg{}), at every training seed (Appendix~\ref{app:seeds}): \nAblRlowAvg{} at $r=0.12$, \nOneOursAvg{} at $r=0.245$, and \nAblRhighAvg{} at $r=0.49$.
The student also keeps more of its connectives as $r$ grows, up to \nAblRhighThr{} per 10K characters at $r=0.49$, close to the initial student's \nOneInitThr{}.

\subsection{Analysis of the Steered Teacher}
\label{sec:analysis}

\paragraph{Style agreement.} For RQ4 we examine two predictions of A2: the teacher's style preferences move toward the student's, and its reasoning stays intact. On held-out pairs, each a correct MATH-500 solution of the initial student and its rewrite, the correlation between the teacher's and the student's log-probability ratios, with the number of rewrites and the length partialled out, rises from \nOneATwoPlain{} to \nOneATwoOurs{} on the first thinking pair and from \nTwoATwoPlain{} to \nTwoATwoOurs{} on the second under the direction, against \nOneATwoRand{} and \nTwoATwoRand{} for a norm-matched random direction (Table~\ref{tab:a2}).

\paragraph{Token-level feedback.} On the teacher's scores of the initial student's samples before training (128 rollouts on 32 prompts), the direction raises the teacher's k1 on the student's wording (from $-2.29$ to $-1.34$ on \emph{Therefore} and from $-2.67$ to $-1.12$ on \emph{However}) and lowers the summed $|A_t|$ over all tokens by 9.7\%; four norm-matched random directions change the wording k1 by $-0.32$ to $+0.02$.

\paragraph{Teacher capability.} On 512 DAPO problems the steered teacher of the first pair solves 65.8\% against 65.0\% unsteered, and that of the second pair 75.98\% against 76.56\% with the same finish rate (79.10\%); these observations are consistent with the style-matched teacher, which has the teacher's content marginal, on both thinking pairs.

\section{Conclusion}

We introduced \method, an on-policy distillation method that steers the teacher into the student's style while it scores the student's rollouts.
An exact split of the OPD objective into content and style terms defines the style-matched teacher, and a direction estimated from content-matched rewrites of the student's own solutions, added to the teacher at the right scale, makes the steered teacher converge to it under A1, R, and A2.
On two thinking pairs the students of all baselines move toward the teacher's word use and the student of \method stays the farthest from it, and on these pairs and a base pair \method outperforms every OPD baseline with the same teacher and training recipe; as a component, the direction also raises plain OPD and five other OPD methods on the first thinking pair (Appendix~\ref{app:plugin}).
Our work connects activation steering with distillation: a direction that changes how a model writes also changes how it judges another model's writing, and OPD transfers this judgement along with the teacher's knowledge.

\section*{Limitations}

Our experiments cover mathematical reasoning and the Qwen3 family, with two thinking pairs and one base pair; the cross-family pair appears only as evidence of the effect.
The rewrite rules are written by hand for each pair and define the content map, so they cover the connectives and the layout we identified and leave other differences in style, such as the length of the thinking, to the steered teacher's scores.
The analysis rests on assumptions about the teacher's representation (A1, A2) and the initial student (A3, Appendix~\ref{app:proofs}) that it does not derive; our readings are consistent with A2 on the thinking pairs, and on the base pair the steered teacher's accuracy rises (Appendix~\ref{app:base}), which A2 excludes.
The scale of the direction, which the analysis leaves free, is chosen from offline readings.
Thinking-pair runs are evaluated at step 50 of a 100-step schedule, and several reproduced baselines fall below their published numbers by 3 to 12 points; the effect of steering is measured within our training recipe.

\section*{Ethical Considerations}
This work uses publicly available models and benchmarks and involves no human subjects.
Its purpose is to make distillation of reasoning models more effective; we are not aware of harms beyond those of training language models.

\bibliography{references}

\clearpage
\appendix
\input{appendix.tex}

\end{document}

%% file: numbers.tex
\newcommand{\nOneInitThr}{15.22}
\newcommand{\nOneInitFin}{69.6}
\newcommand{\nOneTeachThr}{2.42}
\newcommand{\nOneOpdAvg}{45.59}
\newcommand{\nOneOpdFin}{38.5}
\newcommand{\nOneCalAvg}{48.56}
\newcommand{\nOneCalThr}{2.06}
\newcommand{\nOneCalFin}{58.4}
\newcommand{\nOneOursAvg}{51.26}
\newcommand{\nOneOursThr}{7.12}
\newcommand{\nOneOursFin}{64.7}
\newcommand{\nOneBaseThrMax}{2.06}
\newcommand{\nTwoInitThr}{20.37}
\newcommand{\nTwoInitFin}{80.4}
\newcommand{\nTwoTeachThr}{2.34}
\newcommand{\nTwoOpdFin}{54.3}
\newcommand{\nTwoCalAvg}{61.94}
\newcommand{\nTwoCalFin}{59.4}
\newcommand{\nTwoOursAvg}{65.32}
\newcommand{\nTwoOursThr}{16.24}
\newcommand{\nTwoOursFin}{70.9}
\newcommand{\nTwoBaseThrMax}{2.00}
\newcommand{\nAblRandAvg}{49.78}
\newcommand{\nAblRandThr}{2.42}
\newcommand{\nAblFullAvg}{47.34}
\newcommand{\nAblInstrThr}{2.48}
\newcommand{\nAblMaskAvg}{49.89}
\newcommand{\nAblMaskThr}{8.10}
\newcommand{\nAblKoneAvg}{49.29}
\newcommand{\nAblKoneThr}{6.35}
\newcommand{\nAblRlowAvg}{50.07}
\newcommand{\nAblRhighAvg}{50.36}
\newcommand{\nAblRhighThr}{15.90}
\newcommand{\nBaseInitStepFirst}{2.61}
\newcommand{\nBaseInitDispFirst}{32.1}
\newcommand{\nBaseOpdStepFirst}{28.69}
\newcommand{\nBaseOpdDispFirst}{9.5}
\newcommand{\nBaseOursDispFirst}{54.1}
\newcommand{\nBaseOurs}{37.9}
\newcommand{\nBaseOursEight}{38.1}
\newcommand{\nBaseBest}{32.8}
\newcommand{\nBaseOpd}{29.0}
\newcommand{\nOneOursOverOpd}{5.67}
\newcommand{\nOneOursOverCal}{2.69}
\newcommand{\nOneOursOverBest}{1.66}
\newcommand{\nTwoOursOverOpd}{4.74}
\newcommand{\nTwoOursOverCal}{3.38}
\newcommand{\nTwoOursOverBest}{2.16}
\newcommand{\nTwoCalAime}{51.53}
\newcommand{\nTwoOursAime}{63.33}
\newcommand{\nSeedSdMin}{0.09}
\newcommand{\nSeedSdMax}{0.74}
\newcommand{\nBaseOursOverBest}{5.1}
\newcommand{\nBaseOpdEight}{25.9}
\newcommand{\nBaseKone}{42.7}
\newcommand{\nBaseKoneEight}{42.2}
\newcommand{\nSecOursFour}{62.17}
\newcommand{\nSecOursAvg}{51.39}
\newcommand{\nSecOursThr}{7.3}
\newcommand{\nSecOursWait}{22.4}
\newcommand{\nSecInstrFour}{60.23}
\newcommand{\nSecInstrAvg}{49.51}
\newcommand{\nSecCalFour}{60.00}
\newcommand{\nSecCalAvg}{48.43}
\newcommand{\nSecCalWait}{20.1}
\newcommand{\nSecInitFour}{61.00}
\newcommand{\nSecInitAvg}{49.97}
\newcommand{\nSecOpdFour}{57.45}
\newcommand{\nSecOpdAvg}{46.08}
\newcommand{\nSecSealFour}{59.66}
\newcommand{\nSecSealThr}{2.1}
\newcommand{\nSecSealWait}{12.9}
\newcommand{\nSecPostFour}{60.24}
\newcommand{\nSecRampFour}{61.21}
\newcommand{\nSecRampThr}{2.3}
\newcommand{\nSecWholeFour}{50.98}
\newcommand{\nEpPlain}{27.7}
\newcommand{\nEpRand}{34.2}
\newcommand{\nEpSet}{43.7}
\newcommand{\nEpPerp}{41.6}
\newcommand{\nEpConly}{38.9}
\newcommand{\nEpBipo}{41.6}
\newcommand{\nEpTemp}{23.5}
\newcommand{\nOnePubCalGain}{2.3}
\newcommand{\nOneOursCalGain}{2.97}
\newcommand{\nOneReproMaxDiff}{1.0}
\newcommand{\nTwoPubCalGain}{3.1}
\newcommand{\nTwoOursCalGain}{1.36}
\newcommand{\nTwoReproMaxDiff}{1.3}
\newcommand{\nTwoPubInit}{66.6}
\newcommand{\nTwoPubPriv}{64.0}
\newcommand{\nTwoPubOpd}{65.9}
\newcommand{\nOneLongOurs}{37.41}
\newcommand{\nOneLongCal}{34.90}
\newcommand{\nOneLongInit}{35.34}
\newcommand{\nOneLongOpdGain}{8.2}
\newcommand{\nTwoLongOurs}{60.93}
\newcommand{\nTwoLongCal}{54.55}
\newcommand{\nTwoLongInit}{60.29}
\newcommand{\nTwoLongOpdGain}{10.3}
\newcommand{\nTwoLongOpdSb}{53.54}
\newcommand{\nTwoLongCalSb}{54.72}
\newcommand{\nTwoLongOursSb}{61.49}
\newcommand{\nTwoLongOpdSc}{54.84}
\newcommand{\nTwoLongCalSc}{55.32}
\newcommand{\nTwoLongOursSc}{60.04}
\newcommand{\nOneATwoPlain}{0.43}
\newcommand{\nOneATwoOurs}{0.71}
\newcommand{\nOneATwoRand}{0.53}
\newcommand{\nOneATwoInstr}{0.50}
\newcommand{\nOneATwoPairs}{453}
\newcommand{\nTwoATwoPlain}{0.32}
\newcommand{\nTwoATwoOurs}{0.75}
\newcommand{\nTwoATwoRand}{0.35}
\newcommand{\nTwoATwoInstr}{0.37}
\newcommand{\nTwoATwoPairs}{473}
\newcommand{\nOneBandZeroPlain}{25.7}
\newcommand{\nOneBandKeptPlain}{73.7}
\newcommand{\nOneBandZeroOurs}{25.0}
\newcommand{\nOneBandKeptOurs}{75.1}
\newcommand{\nTwoBandZeroPlain}{31.0}
\newcommand{\nTwoBandKeptPlain}{71.2}
\newcommand{\nTwoBandZeroOurs}{30.4}
\newcommand{\nTwoBandKeptOurs}{71.8}
\newcommand{\nOneTokStylePlain}{-0.83}
\newcommand{\nOneTokOtherPlain}{-0.198}
\newcommand{\nOneTokStyleOurs}{-0.43}
\newcommand{\nOneTokOtherOurs}{-0.183}
\newcommand{\nOneTokStyleRand}{-0.79}
\newcommand{\nOneTokOtherRand}{-0.190}
\newcommand{\nOneTokStyleShare}{1.7}
\newcommand{\nTwoTokStylePlain}{-0.47}
\newcommand{\nTwoTokOtherPlain}{-0.127}
\newcommand{\nTwoTokStyleOurs}{-0.18}
\newcommand{\nTwoTokOtherOurs}{-0.121}
\newcommand{\nTwoTokStyleRand}{-0.45}
\newcommand{\nTwoTokOtherRand}{-0.124}
\newcommand{\nTwoTokStyleShare}{2.0}
\newcommand{\nTokRollouts}{256}
\newcommand{\nPlugGainMin}{0.8}
\newcommand{\nPlugGainMax}{4.6}
\newcommand{\nPlugTop}{50.42}
\newcommand{\nPlugOurs}{51.30}
\newcommand{\nPlugThrBaseMin}{1.48}
\newcommand{\nPlugThrBaseMax}{1.92}
\newcommand{\nPlugThrMin}{4.67}
\newcommand{\nPlugThrMax}{7.12}
\newcommand{\nPlugThrCal}{2.03}
\newcommand{\nPlugThrOurs}{6.99}
\newcommand{\nRecipeKept}{12{,}472}
\newcommand{\nRecipeShare}{88.8}
\newcommand{\nRecipeOpd}{45.73}
\newcommand{\nRecipeOpdOurs}{45.85}
\newcommand{\nRecipeThrOpd}{1.57}
\newcommand{\nRecipeCal}{48.39}
\newcommand{\nRecipeCalOurs}{48.84}
\newcommand{\nRecipeThrCal}{1.90}
\newcommand{\nRecipeOurs}{53.26}
\newcommand{\nRecipeThrOurs}{7.45}
\newcommand{\nOneDeltaInit}{0.182}
\newcommand{\nOneDeltaOurs}{0.146}
\newcommand{\nOneDeltaBest}{0.125}
\newcommand{\nOneDeltaLow}{0.104}
\newcommand{\nTwoDeltaInit}{0.202}
\newcommand{\nTwoDeltaOurs}{0.178}
\newcommand{\nTwoDeltaBest}{0.130}
\newcommand{\nTwoDeltaLow}{0.094}
\newcommand{\nTwoDeltaOursInit}{0.136}
\newcommand{\nTwoDeltaMinInit}{0.185}
\newcommand{\nDeltaSdMax}{0.003}
\newcommand{\nOneATwoRlow}{0.57}
\newcommand{\nOneATwoRev}{0.33}
\newcommand{\nTwoATwoRlow}{0.60}
\newcommand{\nTwoATwoRev}{0.36}
\newcommand{\nOneATwoWhole}{0.60}
\newcommand{\nEpStepPlain}{26.3}
\newcommand{\nEpStepRand}{3.2}
\newcommand{\nEpStepSet}{0.6}
\newcommand{\nOneGpqaOverCal}{3.85}
\newcommand{\nTwoGpqaOverCal}{0.88}
\newcommand{\nBootRhigh}{+0.90 [$-$0.39, +2.22]}
\newcommand{\nOneLongOverCal}{2.51}
\newcommand{\nTwoLongOverCal}{6.38}
\newcommand{\nPlugFinMin}{3.5}
\newcommand{\nPlugFinMax}{6.5}
\newcommand{\nPlugGainEx}{4.6}
\newcommand{\nPlugGainPriv}{0.8}
\newcommand{\nRuleLetMeS}{10.8}
\newcommand{\nRuleLetsS}{1.2}
\newcommand{\nRuleThereS}{19.8}
\newcommand{\nRuleSoCS}{13.7}
\newcommand{\nRuleSoS}{10.8}
\newcommand{\nRuleHowS}{3.0}
\newcommand{\nRuleLetMeT}{0.8}
\newcommand{\nRuleLetsT}{10.2}
\newcommand{\nRuleThereT}{2.3}
\newcommand{\nRuleSoCT}{0.1}
\newcommand{\nRuleSoT}{12.1}
\newcommand{\nRuleHowT}{0.1}
\newcommand{\nRuleButT}{4.1}

%% file: tables/tab_main_think.tex
\renewcommand{\arraystretch}{1.12}
\begin{tabular}{l*{7}{c}cc}
\toprule
& \multicolumn{7}{c}{\textbf{Accuracy (avg@16, \%)} $\uparrow$} & \multicolumn{2}{c}{\textbf{Wording}} \\
\cmidrule(lr){2-8}\cmidrule(l){9-10}
\textbf{Method} & MATH-500 & AIME24 & AIME25 & AMC23 & AIME26 & HMMT26 & \textbf{Avg.} & \emph{Ther.} & \emph{But} \\
\midrule
\multicolumn{10}{l}{\textit{Qwen3-4B-Thinking-2507 $\rightarrow$ Qwen3-1.7B}} \\
\textcolor{refgray}{Teacher} & \textcolor{refgray}{95.25} & \textcolor{refgray}{57.08} & \textcolor{refgray}{52.29} & \textcolor{refgray}{93.59} & \textcolor{refgray}{55.21} & \textcolor{refgray}{29.92} & \textcolor{refgray}{63.89} & \textcolor{refgray}{2.42} & \textcolor{refgray}{3.63} \\
\textcolor{refgray}{Initial student} & \textcolor{refgray}{90.64} & \textcolor{refgray}{41.88} & \textcolor{refgray}{33.33} & \textcolor{refgray}{80.62} & \textcolor{refgray}{32.50} & \textcolor{refgray}{22.35} & \textcolor{refgray}{50.22} & \textcolor{refgray}{15.22} & \textcolor{refgray}{18.76} \\
\cmidrule(l){1-10}
OPD \citep{agarwal2024onpolicy} & 89.15 & 33.47 & 29.86 & 75.62 & 26.11 & 19.32 & 45.59 & 1.69 & 5.46 \\
TA-OPD \citep{wang2026teachability} & 89.80 & 36.60 & 31.67 & 77.14 & 28.82 & 20.08 & 47.35 & 1.75 & 6.10 \\
Lightning OPD 2.0 \citep{wu2026lightning2} & 89.04 & 32.08 & 28.61 & 76.56 & 27.08 & 19.38 & 45.46 & 2.03 & 6.23 \\
ExOPD \citep{yang2026learning} & 87.25 & 27.92 & 24.93 & 69.48 & 20.35 & 17.11 & 41.17 & 1.47 & 4.44 \\
EOPD \citep{jin2026entropy} & 90.03 & 36.88 & \underline{32.92} & 78.33 & 30.21 & 20.27 & 48.10 & 1.90 & 5.96 \\
Uni-OPD \citep{hou2026uniopd} & 89.59 & 33.19 & 31.46 & 76.25 & 26.53 & 20.83 & 46.31 & 1.97 & 6.09 \\
Privileged-OPD \citep{kaur2026rethinking} & 89.95 & \underline{39.44} & 32.50 & \underline{80.89} & \underline{31.32} & \underline{23.48} & \underline{49.60} & 1.52 & 7.28 \\
Cal-OPD \citep{he2026calibrating} & \underline{90.07} & 37.64 & 31.87 & 80.21 & 28.54 & 23.04 & 48.56 & 2.06 & 7.88 \\
\cmidrule(l){1-10}
\cellcolor{oursbg}\textbf{\method (ours)} & \cellcolor{oursbg}\textbf{90.50} & \cellcolor{oursbg}\textbf{40.14} & \cellcolor{oursbg}\textbf{35.42} & \cellcolor{oursbg}\textbf{83.12} & \cellcolor{oursbg}\textbf{33.61} & \cellcolor{oursbg}\textbf{24.75} & \cellcolor{oursbg}\textbf{51.26}\dup{+2.7} & \cellcolor{oursbg}7.12 & \cellcolor{oursbg}9.33 \\
\midrule
\multicolumn{10}{l}{\textit{Qwen3-30B-A3B-Thinking-2507 $\rightarrow$ Qwen3-4B}} \\
\textcolor{refgray}{Teacher} & \textcolor{refgray}{97.25} & \textcolor{refgray}{74.79} & \textcolor{refgray}{64.58} & \textcolor{refgray}{97.81} & \textcolor{refgray}{66.88} & \textcolor{refgray}{41.67} & \textcolor{refgray}{73.83} & \textcolor{refgray}{2.34} & \textcolor{refgray}{3.11} \\
\textcolor{refgray}{Initial student} & \textcolor{refgray}{95.58} & \textcolor{refgray}{67.71} & \textcolor{refgray}{57.50} & \textcolor{refgray}{91.72} & \textcolor{refgray}{55.83} & \textcolor{refgray}{35.80} & \textcolor{refgray}{67.36} & \textcolor{refgray}{20.37} & \textcolor{refgray}{16.76} \\
\cmidrule(l){1-10}
OPD \citep{agarwal2024onpolicy} & 94.27 & 48.47 & 49.24 & 90.83 & 50.62 & 30.05 & 60.58 & 1.59 & 4.09 \\
TA-OPD \citep{wang2026teachability} & 94.53 & 50.49 & 50.14 & 92.34 & 51.67 & 29.99 & 61.53 & 1.93 & 4.55 \\
ExOPD \citep{yang2026learning} & 93.06 & 42.43 & 42.01 & 87.24 & 42.36 & 25.13 & 55.37 & 1.15 & 2.52 \\
EOPD \citep{jin2026entropy} & \underline{94.65} & 51.74 & \underline{50.76} & 92.81 & 51.60 & 31.50 & 62.18 & 2.00 & 4.05 \\
Uni-OPD \citep{hou2026uniopd} & 94.43 & 49.17 & 49.03 & 90.10 & 50.07 & 27.71 & 60.09 & 1.97 & 4.20 \\
Privileged-OPD \citep{kaur2026rethinking} & 94.33 & \underline{55.14} & 50.49 & \textbf{93.65} & \underline{52.08} & \textbf{33.27} & \underline{63.16} & 1.75 & 5.07 \\
Cal-OPD \citep{he2026calibrating} & 94.56 & 51.53 & 49.93 & \underline{93.18} & 50.76 & 31.69 & 61.94 & 1.70 & 4.95 \\
\cmidrule(l){1-10}
\cellcolor{oursbg}\textbf{\method (ours)} & \cellcolor{oursbg}\textbf{94.72} & \cellcolor{oursbg}\textbf{63.33} & \cellcolor{oursbg}\textbf{52.92} & \cellcolor{oursbg}93.07 & \cellcolor{oursbg}\textbf{56.04} & \cellcolor{oursbg}\underline{31.82} & \cellcolor{oursbg}\textbf{65.32}\dup{+3.4} & \cellcolor{oursbg}16.24 & \cellcolor{oursbg}10.61 \\
\bottomrule
\end{tabular}

%% file: tables/tab_base.tex
\renewcommand{\arraystretch}{1.12}
\begin{tabular}{l*{5}{c}c}
\toprule
& \multicolumn{5}{c}{\textbf{Sampling (avg@8, \%)} $\uparrow$} & \textbf{Greedy} $\uparrow$ \\
\cmidrule(lr){2-6}\cmidrule(l){7-7}
\textbf{Method} & MATH-500 & GSM8K & Minerva & OlympiadBench & AMC23 & MATH-500 \\
\midrule
\textcolor{refgray}{Initial student} & \textcolor{refgray}{30.4} & \textcolor{refgray}{48.2} & \textcolor{refgray}{7.1} & \textcolor{refgray}{7.9} & \textcolor{refgray}{10.3} & \textcolor{refgray}{37.8} \\
\midrule
OPD \citep{agarwal2024onpolicy} & 29.0 & 53.0 & 8.5 & 6.2 & 10.9 & 31.2 \\
TA-OPD \citep{wang2026teachability} & 22.7 & 47.4 & 6.8 & 4.9 & 10.3 & 27.8 \\
Lightning OPD 2.0 \citep{wu2026lightning2} & 28.0 & 52.3 & 8.0 & 6.7 & 7.8 & 31.8 \\
ExOPD \citep{yang2026learning} & 27.9 & 46.8 & 8.1 & 6.2 & 9.4 & 28.6 \\
EOPD \citep{jin2026entropy} & 26.8 & 48.4 & 7.6 & 6.2 & 8.8 & 29.2 \\
Uni-OPD \citep{hou2026uniopd} & 26.8 & 50.2 & 7.0 & 6.1 & 10.6 & 29.0 \\
Privileged-OPD \citep{kaur2026rethinking} & 27.7 & 50.8 & 8.0 & 7.2 & 7.2 & 30.8 \\
Cal-OPD \citep{he2026calibrating} & 31.6 & 49.7 & 7.0 & 8.6 & 12.5 & 30.0 \\
Mix Distillation \citep{li2025small} & 32.6 & \underline{54.9} & \underline{9.4} & 8.5 & \textbf{15.9} & \underline{39.4} \\
Exemplar prompt \citep{brown2020language} & \underline{32.8} & 48.2 & 8.1 & \underline{9.7} & 13.8 & 35.4 \\
Cold-start SFT \citep{guo2025deepseekr1} & 26.8 & 51.0 & 7.9 & 5.4 & 10.3 & 29.0 \\
\midrule
\cellcolor{oursbg}\textbf{\method (ours)} & \cellcolor{oursbg}\textbf{37.9}\dup{+6.3} & \cellcolor{oursbg}\textbf{57.7} & \cellcolor{oursbg}\textbf{10.0} & \cellcolor{oursbg}\textbf{11.2} & \cellcolor{oursbg}\underline{15.3} & \cellcolor{oursbg}\textbf{43.2} \\
\bottomrule
\end{tabular}

%% file: tables/tab_ablation.tex
\renewcommand{\arraystretch}{1.12}
\begin{tabular}{lccc}
\toprule
\textbf{Variant} & \textbf{Avg4} & \textbf{Avg.} $\uparrow$ & \emph{Ther.} \\
\midrule
\cellcolor{oursbg}\textbf{\method} & \cellcolor{oursbg}62.29 & \cellcolor{oursbg}51.26 & \cellcolor{oursbg}7.12 \\
\midrule
\multicolumn{4}{l}{\textit{Direction}} \\
No direction (Cal-OPD) & 59.95 & 48.56\ddown{$-$2.69} & 2.06 \\
Random direction & 61.27 & 49.78\ddown{$-$1.48} & 2.42 \\
Whole-trace direction & 58.44 & 47.34\ddown{$-$3.92} & 3.43 \\
\midrule
\multicolumn{4}{l}{\textit{Alternatives to steering}} \\
Teacher-prompt instruction & 60.76 & 49.71\ddown{$-$1.55} & 2.48 \\
Mask on rewritten tokens & 61.14 & 49.89\ddown{$-$1.36} & 8.10 \\
\midrule
\multicolumn{4}{l}{\textit{Loss}} \\
k1 loss & 60.21 & 49.29\ddown{$-$1.97} & 6.35 \\
\midrule
\multicolumn{4}{l}{\textit{Steering strength $r$ (\method: $r{=}0.245$)}} \\
$r{=}0.12$ & 61.21 & 50.07\ddown{$-$1.19} & 4.08 \\
$r{=}0.49$ & 60.80 & 50.36\ddown{$-$0.90} & 15.90 \\
\bottomrule
\end{tabular}

%% file: appendix.tex
\renewcommand{\dbltopfraction}{0.9}\renewcommand{\topfraction}{0.9}\renewcommand{\textfraction}{0.05}\setcounter{dbltopnumber}{3}\setcounter{topnumber}{3}
\section{Assumptions and Proofs}
\label{app:proofs}

\subsection{Setting and Assumptions}

A prompt is fixed and omitted. Responses have at most $n_{\max}$ tokens, so every sum over responses is finite, and $p_\theta$, $p_0$, $q$ have full support. For a content map $C$, $p_C=p\circ C^{-1}$ and $p(\cdot\mid c)$ is the distribution of $y$ given $C(y)=c$.

\paragraph{C0 (incremental content).} $C$ is defined on prefixes, and appending a token $v$ to a prefix $s$ appends its content increment: $C(sv)=C(s)+k(v\mid s)$, where $k(v\mid s)$ is empty for a style insertion and tokens with the same nonempty increment are style variants of one another.

\paragraph{A1 (additive representation with content-free style mean).} At layer $L$ the teacher's mean hidden state over a response is $h(y)=a(C(y))+b(y)+e$ with $\E[e\mid y]=0$, and $\E_{y\sim p_0(\cdot\mid c)}b(y)=\mu_S$, $\E_{y\sim q(\cdot\mid c)}b(y)=\mu_T$ for every prompt and every $c$. This makes $a$ and $b$ identifiable up to a constant: $a'=a+g$, $b'=b-g\circ C$ keeps the conditional mean of $b'$ constant only if $g$ is constant. The style shift is $\delta=\mu_S-\mu_T$. The student-side expectations in A1 and R are over the solutions in which at least one rewrite rule applies, the population from which the pairs are drawn; on a solution that no rule changes, $y'=y$, and R would force $\mu_S=\mu_T$.

\paragraph{R (rewrites).} The rewrite $y'$ of a student solution $y$ satisfies $C(y')=C(y)$ and $\E[b(y')\mid C(y)=c]=\mu_T$ for every prompt and every $c$.

\paragraph{A2 (steering along the style shift).} For some scale $\alpha^*>0$, the same for every prompt, the teacher $q_v$ with $v$ added to its layer-$L$ state at every position satisfies $q_{\alpha^*\delta,C}=q_C$ and $q_{\alpha^*\delta}(\cdot\mid c)=p_0(\cdot\mid c)$, and $v\mapsto q_v(y)$ is continuous at $\alpha^*\delta$ for every $y$. A2 constrains the direction of the steering vector and leaves its scale free.

\paragraph{A2c (steering the verifier views).} For the teachers $q^+$ and $q^-$ that read Cal-OPD's positive or negative verifier sentence, the same vector $\alpha^*\delta$ satisfies A2: $q^j_{\alpha^*\delta,C}=q^j_C$ and $q^j_{\alpha^*\delta}(\cdot\mid c)=p_0(\cdot\mid c)$, $j\in\{+,-\}$. The direction is estimated on the plain view only; A2c says that the verifier sentence changes only the teacher's content.

\paragraph{A3 (style does not predict content under the initial student).} For every prefix $s$, the distribution of $C(y)$ under $y\sim p_0(\cdot\mid y\text{ extends }s)$ depends on $s$ only through $C(s)$.

Corollaries~\ref{cor:mask}, \ref{cor:calsmdescent} and Propositions~\ref{prop:token}(iii), \ref{prop:calsm}(ii) need A3; Propositions~\ref{prop:token}(i)--(ii), \ref{prop:cal}, \ref{prop:calsm}(i) and Corollary~\ref{cor:calplain} hold without it. A3 can fail for responses that reach the cap $n_{\max}$, since style choices of different lengths then leave different room for later content.

\paragraph{The k1 loss.} With the state distribution held fixed, the expected update of the k1 loss with the advantage of Equation~\eqref{eq:k1} is the gradient of $\sum_t\KL(p_\theta(\cdot\mid y_{<t})\,\|\,q(\cdot\mid y_{<t}))$.

\paragraph{Aggregation.} The results are stated for the summed objective of Equation~\eqref{eq:opd}. Our training loss, like that of \citet{he2026calibrating}, divides the token losses of each response by its length $T(y)$ (Table~\ref{tab:recipe}), which weights each response by $1/T(y)$. The advantages do not depend on this weight, so Propositions~\ref{prop:objective}(ii), \ref{prop:token}, and~\ref{prop:calsm}, which concern advantages, hold under either aggregation; the objective split of Proposition~\ref{prop:objective}(i) and the gradient identities of Propositions~\ref{prop:gradsplit} and~\ref{prop:descent} refer to the summed objective.

\subsection{Proofs for Section~\ref{sec:method}}

\paragraph{Equation~\eqref{eq:split}.} For $c=C(y)$, $p(y)=p_C(c)\,p(y\mid c)$ and $q(y)=q_C(c)\,q(y\mid c)$; take logarithms and the expectation under $p$.

\paragraph{Proposition~\ref{prop:objective}.} (i) $q^*_C=q_C$ and $q^*(\cdot\mid c)=p_0(\cdot\mid c)$; apply Equation~\eqref{eq:split}. If another teacher $q'$ with $q'_C=q_C$ has $W(\theta_0;q')=0$, then $q'(\cdot\mid c)=p_0(\cdot\mid c)$ for every $c$ with $p_{0,C}(c)>0$, which under full support is every $c$, so $q'=q^*$. (ii) $\log q^*(y)-\log p_0(y)=\log q_C(c)+\log p_0(y\mid c)-\log p_{0,C}(c)-\log p_0(y\mid c)=A_C(c)$. \qed

\paragraph{Proposition~\ref{prop:estimator}.} $h(y_i)-h(y'_i)=b(y_i)-b(y'_i)+e_i-e'_i$ because $C(y'_i)=C(y_i)$. Taking expectations, $\E[b(y)]=\mu_S$ under A1 (the student's solutions are drawn from $p_0$ given their content) and $\E[b(y')]=\mu_T$ under R. The variance, $\mathrm{Var}(b(y)-b(y')+e-e')/N$, follows from independence over pairs and has no content term. For the set difference, $\E_S[h]-\E_T[h]=\E_S[a]-\E_T[a]+\mu_S-\mu_T$. By the law of large numbers $\mathbf{d}\to\delta$, so $\alpha^*\mathbf{d}\to\alpha^*\delta$, and the continuity in A2 gives $q_{\alpha^*\mathbf{d}}(y)\to q^*(y)$; since responses have bounded length, every prefix probability is a finite sum, so $q_{\alpha^*\mathbf{d}}(v\mid s)\to q^*(v\mid s)$. The scale used in training, $\alpha=r\|\bar{\mathbf{h}}_T\|/\|\mathbf{d}\|$, gives $\alpha\mathbf{d}=r\|\bar{\mathbf{h}}_T\|\,\mathbf{d}/\|\mathbf{d}\|\to r\|\bar{\mathbf{h}}_T\|\,\delta/\|\delta\|$ for $\delta\neq 0$, which equals $\alpha^*\delta$ at $r^*=\alpha^*\|\delta\|/\|\bar{\mathbf{h}}_T\|$; the analysis does not determine $r^*$, and Appendix~\ref{app:rewrite} gives how $r$ is chosen. Under A2c the same holds for the two verifier views, and the Cal-OPD advantage and band, continuous in the three views' log-probabilities, converge to those of Proposition~\ref{prop:calsm}. If $v\mapsto q_v(y)$ is differentiable at $\alpha^*\delta$, the error is $O_p(N^{-1/2})$ and carries no content variance. \qed

\subsection{Further Results}
\label{app:further}

This section states and proves the results that Section~\ref{sec:method} summarizes in prose.

\begin{proposition}[Advantage and Gradient Split]
\label{prop:gradsplit}
With $c=C(y)$, the sequence-level advantage splits as $\log q(y)-\log p_\theta(y)=A_C(c)+A_W(y)$, with $A_C(c)=\log q_C(c)-\log p_{\theta,C}(c)$ and $A_W(y)=\log q(y\mid c)-\log p_\theta(y\mid c)$, and term by term
\begin{align*}
-\nabla F(\theta)&=\E_{y\sim p_\theta}\big[\nabla\log p_\theta(y)\,A_C(C(y))\big],\\
-\nabla W(\theta;q)&=\E_{y\sim p_\theta}\big[\nabla\log p_\theta(y)\,A_W(y)\big].
\end{align*}
\end{proposition}

Proposition~\ref{prop:gradsplit} shows that the OPD gradient $\nabla\mathcal{L}=\nabla F+\nabla W$ includes content and style with unit coefficients, and at $\theta_0$ the style gap is $W(\theta_0;q)=-\E[A_W]$.

\paragraph{Proof.} The split of the advantage follows from the factorization above. Next, $\nabla\log p_\theta(y)=\nabla\log p_{\theta,C}(c)+\nabla\log p_\theta(y\mid c)$ and $\E_{y\sim p_\theta(\cdot\mid c)}\nabla\log p_\theta(y\mid c)=0$. Since $A_C$ depends on $c$ only, the first expectation equals $\E_c[\nabla\log p_{\theta,C}(c)A_C(c)]=-\nabla F$. For $W$, $\E_{y\mid c}[A_W]=-\KL_c$ with $\KL_c=\KL(p_\theta(\cdot\mid c)\,\|\,q(\cdot\mid c))$, and $\E_{y\mid c}[\nabla\log p_\theta(y\mid c)A_W(y)]=-\nabla\KL_c$; hence the second expectation is $-\E_c[\nabla\log p_{\theta,C}(c)\KL_c+\nabla\KL_c]=-\nabla W$. \qed

\begin{proposition}[Descent of the Content Term]
\label{prop:descent}
Let one update be $\theta_1=\theta_0-\eta Pg$ with $P$ positive definite and $g$ the expected gradient.
Under $q^*$, $g=\nabla F(\theta_0)$ and $F(\theta_1)=F(\theta_0)-\eta\,\nabla F^\top P\,\nabla F+O(\eta^2)$, which decreases for small $\eta$ whenever $\nabla F(\theta_0)\neq 0$.
Under $q$, $g=\nabla F+\nabla W(\theta_0;q)$, and $F$ increases for small $\eta$ whenever $\nabla F^\top P\,\nabla W<-\nabla F^\top P\,\nabla F$.
If $\nabla W(\cdot;p_0)$ is $K$-Lipschitz, then $\|\nabla W(\theta;p_0)\|\le K\|\theta-\theta_0\|$, so the anchor acts at second order near $\theta_0$, while the style gradient under $q$ is of order one from the first step.
\end{proposition}

Proposition~\ref{prop:descent} shows how learning the teacher's style can cost content: when the style gradient conflicts with the content gradient, the first steps move the student's content away from the teacher's.

\paragraph{Proof.} Under $q^*$, $\mathcal{L}=F+W(\cdot;p_0)$ and $W(\theta;p_0)\ge 0$ attains its minimum $0$ at $\theta_0$, so $\nabla W(\theta_0;p_0)=0$ and $g=\nabla F(\theta_0)$; a first-order expansion of $F$ gives the stated decrease. Under $q$, the same expansion with $g=\nabla F+\nabla W(\theta_0;q)$ gives $F(\theta_1)=F(\theta_0)-\eta\nabla F^\top P(\nabla F+\nabla W)+O(\eta^2)$. The Lipschitz statement is $\|\nabla W(\theta;p_0)-\nabla W(\theta_0;p_0)\|\le K\|\theta-\theta_0\|$ with $\nabla W(\theta_0;p_0)=0$. The update form covers SGD, Adam at its first step with $\epsilon>0$, and global gradient-norm clipping as a positive scalar factor. \qed

\begin{proposition}[Token Advantages]
\label{prop:token}
(i) (Exact.) Given a prefix $s$, write $r(0)$ for a model's mass on style insertions and $r(k\mid +)=r(k)/(1-r(0))$ for its distribution over nonempty increments. For a sampled token $v$ with nonempty increment $k$,
\begin{equation*}
A_t=\underbrace{\log\tfrac{1-q(0)}{1-p_\theta(0)}}_{\text{branching}}+\underbrace{\log\tfrac{q(k\mid +)}{p_\theta(k\mid +)}}_{\text{content}}+\underbrace{\log\tfrac{q(v\mid k)}{p_\theta(v\mid k)}}_{\text{variant}},
\end{equation*}
and for a style insertion $A_t=\log\frac{q(0)}{p_\theta(0)}+\log\frac{q(v\mid 0)}{p_\theta(v\mid 0)}$, all style.
(ii) (Exact.) Let $\rho(c)=q_C(c)/p_{0,C}(c)$ and $V(s)=\E_{y\sim p_0}[\rho(C(y))\mid y\text{ extends }s]$. Then $q^*(v\mid s)=p_0(v\mid s)\,V(sv)/V(s)$, so at $\theta_0$ the advantage under $q^*$ is $A^*_t=\log V(sy_t)-\log V(s)$, and the token advantages of a response sum to $A_C(C(y))$.
(iii) Assume A3: under $p_0$, the distribution of the content that follows a prefix $s$ depends on $s$ only through $C(s)$. Then at every prefix the branching and variant terms of (i) vanish under $q^*$ at $\theta_0$, style insertions have $A^*_t=0$, and a content token carries the content term alone.
\end{proposition}

Proposition~\ref{prop:token} shows where the plain teacher's style enters a token's advantage: the branching term penalizes a content word wherever the teacher would first have inserted a label, and the variant term penalizes \emph{Therefore} wherever the teacher would have written \emph{So}.
Under $q^*$ both terms vanish at initialization.
Without A3, which fails when a style choice predicts the content that follows, part (ii) still holds and a style token's advantage is nonzero only through that prediction.

\paragraph{Proof.} (i) $q(v)=(1-q(0))\,q(k\mid +)\,q(v\mid k)$ and likewise for $p_\theta$; for a style insertion, $q(v)=q(0)\,q(v\mid 0)$. (ii) $q^*(s)=\sum_{y\text{ ext. }s}q_C(C(y))\,p_0(y)/p_{0,C}(C(y))=\sum_{y\text{ ext. }s}p_0(y)\rho(C(y))=p_0(s)V(s)$; take the ratio at $sv$ and $s$. The sum over $t$ telescopes to $\log V(y)-\log V(\emptyset)=\log\rho(C(y))=A_C(C(y))$ at $\theta_0$. (iii) Under A3, $V(s)=\E[\rho(C(y))\mid C(s)]=:\bar V(C(s))$. A style insertion leaves $C(s)$ unchanged (C0), so $q^*(v\mid s)=p_0(v\mid s)$, and summing over insertions gives $q^*(0\mid s)=p_0(0\mid s)$. Every $v$ with increment $k$ has $C(sv)=C(s)+k$, so $q^*(v\mid s)/p_0(v\mid s)=\bar V(C(s)+k)/\bar V(C(s))$ is the same for all variants of $k$, and normalizing within $k$ gives $q^*(v\mid k,s)=p_0(v\mid k,s)$. The branching and variant terms of (i) then vanish at $\theta_0$, leaving $\log\bar V(C(s)+k)-\log\bar V(C(s))$. \qed

\begin{corollary}[Masking Keeps the Style Terms]
\label{cor:mask}
Under C0 and A3, with the plain teacher $q$, zeroing $A_t$ on style insertions leaves the branching and variant terms on every content-carrying token, and zeroing $A_t$ on a set of variant tokens removes their content term together with their style terms while leaving all three terms on every other token. Under $q^*$ at $\theta_0$ both style terms are zero on every token and every content term is kept.
\end{corollary}

\paragraph{Proof.} With the plain teacher, Proposition~\ref{prop:token}(i) gives the three terms on every content-carrying token; zeroing the advantage on insertions leaves those terms, and zeroing it on a set of variant tokens removes all three terms on those tokens only. Under $q^*$, Proposition~\ref{prop:token}(iii) gives zero style terms on every token. At each prefix the token-level objective splits over insertion, increment, and variant:
\begin{align*}
&\KL\big(p_\theta(\cdot\mid s)\,\|\,q^*(\cdot\mid s)\big)\\
&\quad=\KL\big(\mathrm{Bern}(p_\theta(0))\,\|\,\mathrm{Bern}(p_0(0))\big)\\
&\quad+(1-p_\theta(0))\,\KL\big(p_\theta(k\mid +)\,\|\,q^*(k\mid +)\big)\\
&\quad+\E_k\KL\big(p_\theta(v\mid k)\,\|\,p_0(v\mid k)\big),
\end{align*}
whose first and last terms are anchors minimized at $\theta_0$, so Proposition~\ref{prop:descent} holds at the token level with $F$ replaced by the summed middle term. \qed

\paragraph{The Cal-OPD loss.}
Cal-OPD \citep{he2026calibrating} scores each token three times: $l_0(v)=\log q(v\mid s)$ at the prefix $s=y_{<t}$, and $l_+(v)$, $l_-(v)$ with a positive or a negative verifier sentence placed before the problem.
With $\lambda\ge 0$, the thresholds are $\tau^+(v)=\lambda\max(0,\,l_0-l_+,\,l_0-l_-)$ and $\tau^-(v)=\lambda\max(0,\,l_+-l_0,\,l_--l_0)$, the band is $[L,U]=[l_0-\tau^+,\,l_0+\tau^-]$, and with $l_S=\log p_\theta(v\mid s)$ the advantage of a sampled token is
\begin{equation}
A^{\mathrm{cal}}=[L-l_S]_+-[l_S-U]_+.
\label{eq:cal}
\end{equation}

\begin{proposition}[Cal-OPD as OPD toward a Box]
\label{prop:cal}
(i) $A^{\mathrm{cal}}=S_v(A)$, with $A=l_0(v)-l_S$ the k1 advantage and $S_v(a)=(a-\tau^+(v))_+-(-a-\tau^-(v))_+$ an asymmetric soft threshold.
(ii) With the state held fixed, $\E_{v\sim p_\theta}[\nabla\log p_\theta(v\mid s)\,A^{\mathrm{cal}}]=-\nabla D^{\mathrm{cal}}_s(p_\theta(\cdot\mid s))$, where $D^{\mathrm{cal}}_s(p)=\sum_v[p(v)\log(p(v)/b(v))-p(v)+b(v)]$ and $b(v)=\mathrm{clip}(p(v),\,q(v\mid s)e^{-\tau^+(v)},\,q(v\mid s)e^{\tau^-(v)})$.
(iii) $D^{\mathrm{cal}}_s\ge 0$ is convex, zero exactly on the box $B_s=\prod_v[q(v\mid s)e^{-\tau^+(v)},\,q(v\mid s)e^{\tau^-(v)}]$, and equals $\KL(p\,\|\,q(\cdot\mid s))$ at $\lambda=0$.
\end{proposition}

By Proposition~\ref{prop:cal}, Cal-OPD moves OPD's target from the teacher's distribution to a box around it.

\paragraph{Proof.} (i) If $A>0$, then $l_S<l_0\le U$, so $[l_S-U]_+=0$ and $[L-l_S]_+=(A-\tau^+)_+$; $A<0$ is symmetric. (ii) Write $H_v(u)=u\log(u/b_v(u))-u+b_v(u)$. Above the box, $b_v=qe^{\tau^-}$ and $H_v'(u)=\log u-\log q-\tau^-=-S_v(\log q-\log u)$; below it, $H_v'(u)=\log u-\log q+\tau^+=-S_v(\log q-\log u)$; inside, $H_v=0=S_v$. Hence $\nabla D^{\mathrm{cal}}_s=\sum_v H_v'(p(v))\nabla p(v)=-\sum_v p(v)\nabla\log p(v)\,S_v(A_v)$. (iii) $H_v\ge 0$ with equality exactly on the box, since $u\log u$ is strictly convex, and $H_v'$ is nondecreasing; at $\lambda=0$, $\sum_v[p\log(p/q)-p+q]$ is the KL divergence on the simplex. \qed

\begin{corollary}[Cal-OPD with the Plain Teacher]
\label{cor:calplain}
At $\theta_0$, $A^{\mathrm{cal}}=S_v(A_{\mathrm{br}}+A_C+A_{\mathrm{var}})$ on a content-carrying token and $S_v(A_{\mathrm{br}}+A_{\mathrm{var}})$ on a style insertion, with the terms of Proposition~\ref{prop:token}(i). Hence (a) a style insertion is trained whenever $A_{\mathrm{br}}+A_{\mathrm{var}}$ lies outside $[-\tau^-(v),\tau^+(v)]$; (b) on a content-carrying token the style terms move the argument of the threshold, $|S_v(A_C+A_{\mathrm{st}})-S_v(A_C)|\le|A_{\mathrm{st}}|$ with $A_{\mathrm{st}}=A_{\mathrm{br}}+A_{\mathrm{var}}$: the content term is dropped when $A_C$ lies outside the band and $A_C+A_{\mathrm{st}}$ inside it, and reversed in sign when $A_C>\tau^+$ and $A_C+A_{\mathrm{st}}<-\tau^-$; (c) $p_0(\cdot\mid s)$ lies in $B_s$ only if every token's full log-ratio, style terms included, lies inside its band.
\end{corollary}

\paragraph{Proof.} Combine Propositions~\ref{prop:token}(i) and~\ref{prop:cal}(i); $S_v$ is 1-Lipschitz. \qed

\begin{proposition}[Cal-OPD with Style-Matched Views]
\label{prop:calsm}
Let the three views be style-matched, $q^{*j}(y)=q^j_C(C(y))\,p_0(y\mid C(y))$ for $j\in\{0,+,-\}$, and $\Delta_j(v)=\log V_j(sv)-\log V_j(s)$ as in Proposition~\ref{prop:token} with $\rho_j=q^j_C/p_{0,C}$. At $\theta_0$:
(i) $l_j(v)-\log p_0(v\mid s)=\Delta_j(v)$, so the advantage and the band depend on the teacher only through its three content marginals;
(ii) under C0 and A3, every style insertion has $A=0$ and $\tau^+=\tau^-=0$, hence $A^{\mathrm{cal}}=0$, and all variants $v$ of one increment $k$ share the advantage and the thresholds $\tau^\pm$, so the band of $v$ is that of $k$ shifted by $\log p_0(v\mid k)$.
\end{proposition}

By Proposition~\ref{prop:calsm}, style-matched views compute the thresholds from content alone.

\paragraph{Proof.} (i) Apply Proposition~\ref{prop:token}(ii) to each view; $p_0$ cancels in $l_0-l_\pm$. (ii) Apply Proposition~\ref{prop:token}(iii) to each view; A3 is a property of $p_0$ alone, so it serves all three. \qed

\begin{corollary}[Descent of the Content Term under the Cal-OPD Loss]
\label{cor:calsmdescent}
Under C0 and A3, let $M_s$ be the set of students with the initial student's style at $s$: $p(0\mid s)=p_0(0\mid s)$, $p(v\mid 0,s)=p_0(v\mid 0,s)$, and $p(v\mid k,s)=p_0(v\mid k,s)$ for every nonempty $k$. Write $F^{\mathrm{cal}}_s(p)=\sum_{k\neq\emptyset}[p(k)\log(p(k)/b_k)-p(k)+b_k]$ with $b_k=\mathrm{clip}(p(k),\,q^*(k\mid s)e^{-\tau^+(k)},\,q^*(k\mid s)e^{\tau^-(k)})$, the thresholds of Proposition~\ref{prop:calsm}(ii). Then (a) $D^{\mathrm{cal}}_s(p)$ computed against the style-matched views equals $F^{\mathrm{cal}}_s(p)$ for every $p\in M_s$; (b) at $\theta_0$ the expected Cal-OPD update is $-\nabla F^{\mathrm{cal}}(\theta_0)$ with $F^{\mathrm{cal}}=\sum_s w(s)F^{\mathrm{cal}}_s(p_\theta(\cdot\mid s))$ at fixed state weights, and under the update of Proposition~\ref{prop:descent} $F^{\mathrm{cal}}$ strictly decreases for small $\eta$ whenever $\nabla F^{\mathrm{cal}}(\theta_0)\neq 0$.
\end{corollary}

\paragraph{Proof.} (a) On $M_s$ a variant $v$ of $k$ has $p(v)=p(k)p_0(v\mid k)$ and, by Proposition~\ref{prop:token}(iii), $q^*(v\mid s)=q^*(k\mid s)p_0(v\mid k)$; its thresholds are those of $k$ (Proposition~\ref{prop:calsm}(ii)), so $b_v=p_0(v\mid k)\,b_k$ and its term in $D^{\mathrm{cal}}_s$ is $p_0(v\mid k)$ times the $k$ term of $F^{\mathrm{cal}}_s$, and the variants of $k$ sum to it; an insertion has $p(v)=p_0(v\mid s)=q^*(v\mid s)$ and a zero band, so its term is $0$. (b) At $\theta_0$, $A^{\mathrm{cal}}=S_k(\log q^*(k\mid s)-\log p_0(k\mid s))$ for every variant of $k$ and $0$ on insertions, so $\sum_v\nabla p(v)A^{\mathrm{cal}}_v=\sum_k\nabla p(k)S_k(\cdot)=-\nabla F^{\mathrm{cal}}_s$ as in Proposition~\ref{prop:cal}(ii). \qed

The soft threshold does not split additively, so beyond $\theta_0$ and off $M_s$ the Cal-OPD objective is not the sum of a content term and a style anchor; the neighbourhood statement of Proposition~\ref{prop:descent} is not claimed for this loss.

\subsection{Existing Methods in These Terms}

Mix Distillation lowers $W$ by replacing $q$ with a smaller teacher $q'$, so the content target becomes $q'_C$. Cal-OPD is OPD toward the box $B_s$ (Proposition~\ref{prop:cal}): it removes whatever part of the advantage, style or content, lies inside the teacher's verifier sensitivity and keeps the style terms outside it (Corollary~\ref{cor:calplain}). TA-OPD applies the loss at positions selected by a teachability score computed from the student's and the teacher's top-$K$; the selection does not depend on whether a position is a style or a content choice. OPD$^2$ and ExOPD replace the student or the reference in the reward by a base or reference model, whose subtracted log-probabilities cover content and style tokens alike. The style-matched teacher keeps $A_C$ and sets the style advantage to zero at $\theta_0$ (Propositions~\ref{prop:objective} and~\ref{prop:token}); under the Cal-OPD loss its advantage and band depend on the content marginals only (Proposition~\ref{prop:calsm}).

\section{Rewrites, Direction, and Strength}
\label{app:rewrite}

\paragraph{Thinking pairs.}
The student's correct traces on 798 DAPO problems (the first pair) are rewritten by five rules applied to the thinking text: a sentence-initial ``Therefore,'', ``Thus,'', or ``Hence,'' becomes ``So''; ``However,'' becomes ``But''; ``So,'' becomes ``So''; ``Let me'' and ``let me'' become ``Let's'' and ``let's''. The rules come from the two models' solutions to the same 1{,}500 DAPO problems, where the student has expressions that the teacher replaces by its own. Per 10K characters of thinking, the student writes ``Let me'' \nRuleLetMeS{} times and the teacher \nRuleLetMeT{}, against \nRuleLetsS{} and \nRuleLetsT{} for ``Let's''; ``Therefore,'' \nRuleThereS{} and \nRuleThereT{}, and ``So,'' with a comma \nRuleSoCS{} and \nRuleSoCT{}, against \nRuleSoS{} and \nRuleSoT{} for ``So'' without one; and ``However'' \nRuleHowS{} and \nRuleHowT{}, where the teacher contrasts with ``But'' (\nRuleButT{}). Re-checking words (``Wait'', ``Hmm'', ``Actually''), phrases that give up on a problem, and ``Alternatively'' stay as written, so they enter the direction only through the rewritten words before them; the teacher has no counterpart of ``Alternatively''. Traces in which no rule applies are dropped. The teacher's states before the first rewritten token are identical in the two copies, which checks the alignment. The second pair uses the same rules on its own student's correct traces on 1{,}500 DAPO problems, with $\|\bar{\mathbf{h}}_T\|$ measured on the teacher's own traces.

\paragraph{Base pair.}
Qwen3-4B-Base writes numbered one-line steps (``Step $N$:'' 2{,}019 times in 500 held-out answers), separated by single line breaks, with inline math; Qwen3-0.6B-Base writes paragraphs with displayed equations (display math in 0.45 of its solutions, the teacher's in 0.12). The student's own step headings become ``Step $N$: T'' with markdown removed; without headings, every paragraph that opens with prose opens a step, and a single paragraph is split by sentences; lines inside a step are joined, markup is removed, and displayed equations without aligned rows become inline math joined to the preceding line. A copy is kept only if, with ``Step $N$:'', headings, list numbers, and markup removed from both sides, its words and math spans equal the original's (828 of 900).

\paragraph{Layer.}
We steer at layer $L=8$, which lies in the lower quarter of each teacher.
Lower layers mainly encode surface features such as word choice and format, and semantic features build up in higher layers \citep{jawahar2019bert,geva2021transformer}, so a lower layer suits a direction that should change the wording and keep the content.
\citet{turner2023activation} also find that less abstract properties are best steered at earlier layers.

\paragraph{Strength.}
The ratio $r=\alpha\|\mathbf{d}\|/\|\bar{\mathbf{h}}_T\|$ is chosen before training from the steered teacher's scores of the initial student's samples and of its own writing. On the first thinking pair, $r=0.245$ ($\alpha=24.68$) halves the teacher's penalty on the student's wording (\emph{However} $-2.67\rightarrow-1.12$) while the teacher's log-probability of its own traces moves by $-0.025$ nats per token (the whole-trace direction at $r=0.49$: $-0.244$, with the teacher's own accuracy falling from 0.650 to 0.523). On the base pair, $r=0.54$ ($\alpha=11.11$ for the 4B-Base teacher, 12.64 for the 8B-Base teacher) turns the step-1 advantage gap of the line openers from 0.55 nats to $-0.42$, and the teacher's own-text log-probability moves by $-0.165$.

\paragraph{The steered teacher on held-out pairs.}
A2 makes the steered teacher's log-probability ratio of two content-matched traces equal to the student's.
Table~\ref{tab:a2} compares the two ratios on held-out pairs, each a correct MATH-500 solution of the initial student and its rewrite (\nOneATwoPairs{} pairs on the first pair, \nTwoATwoPairs{} on the second).
With the number of rewrites and the length partialled out, the correlation between the teacher's and the student's ratios rises from \nOneATwoPlain{} to \nOneATwoOurs{} on the first pair and from \nTwoATwoPlain{} to \nTwoATwoOurs{} on the second under the direction; a random direction reaches \nOneATwoRand{} and \nTwoATwoRand{}, and the teacher-prompt instruction \nOneATwoInstr{} and \nTwoATwoInstr{}.
The agreement grows with the strength, from \nOneATwoRlow{} and \nTwoATwoRlow{} at $r=0.12$ to the values at $r=0.245$, and reversing the direction removes the gain (\nOneATwoRev{} and \nTwoATwoRev{}).
The whole-trace direction reaches \nOneATwoWhole{} on the first pair, below the content-matched one, as Proposition~\ref{prop:estimator} suggests for a direction that also carries a content difference.
These readings answer the first part of RQ4: the direction moves the teacher's preferences toward the student's, the change that A2 describes, and pairing the solutions by content brings them closer.

\paragraph{The steered teacher in training.}
The training logs record, at every step, the share of response tokens with $A^{\mathrm{cal}}=0$ and the ratio of the summed $|A^{\mathrm{cal}}|$ to the summed k1 $|A_t|$ of Equation~\eqref{eq:k1}.
At the first step, where every run scores samples of the initial student, Cal-OPD and \method give zero advantage to \nOneBandZeroPlain{}\% and \nOneBandZeroOurs{}\% of the tokens on the first pair and to \nTwoBandZeroPlain{}\% and \nTwoBandZeroOurs{}\% on the second, and the ratio is \nOneBandKeptPlain{}\% and \nOneBandKeptOurs{}\% on the first pair and \nTwoBandKeptPlain{}\% and \nTwoBandKeptOurs{}\% on the second (means over three seeds).
At the strength used in training ($r=0.245$), steering changes the share of tokens that receive a nonzero advantage by less than one percentage point on either thinking pair.
To see where the advantage changes, we score \nTokRollouts{} samples of the initial student, one on each of \nTokRollouts{} training prompts and sampled as at the first step, with the plain teacher, the steered teacher, and a norm-matched random direction, computing $A^{\mathrm{cal}}$ as in training, and split the response tokens into those that the rewrite rules change (\nOneTokStyleShare{}\% and \nTwoTokStyleShare{}\% of the tokens) and the others.
On the tokens that the rules change, the mean $A^{\mathrm{cal}}$ is \nOneTokStylePlain{} with the plain teacher, \nOneTokStyleOurs{} with the steered teacher, and \nOneTokStyleRand{} with the random direction on the first pair, and \nTwoTokStylePlain{}, \nTwoTokStyleOurs{}, and \nTwoTokStyleRand{} on the second; on the other tokens it is \nOneTokOtherPlain{}, \nOneTokOtherOurs{}, and \nOneTokOtherRand{} on the first pair and \nTwoTokOtherPlain{}, \nTwoTokOtherOurs{}, and \nTwoTokOtherRand{} on the second.
The direction thus lowers the teacher's penalty on the tokens that the rules change, which the random direction leaves near its plain level.
This is the change that the analysis asks for: under a style-matched teacher the advantage of a style choice is zero at initialization (Proposition~\ref{prop:calsm}), and the steered teacher moves it toward zero.

\begin{table*}[t]
\centering
\footnotesize
\setlength{\tabcolsep}{8pt}
\input{tables/tab_a2.tex} 
\caption{Agreement between the teacher's and the student's log-probability ratios $\log\frac{q(y)}{q(y')}$ and $\log\frac{p_0(y)}{p_0(y')}$ on held-out pairs: $y$ is a correct MATH-500 solution of the initial student and $y'$ its rewrite, and A2 makes the two ratios equal. Corr.\ is their correlation over pairs with the number of rewrites and the response length partialled out; the interval is the 95\% percentile interval of its change from the plain teacher over 5{,}000 bootstrap samples of pairs.}
\label{tab:a2}
\end{table*}

\begin{algorithm}[t]
\caption{\method}
\label{alg:smopd}
\begin{algorithmic}[1]
\Require student $p_{\theta_0}$, teacher $q$, rewrite rules $\mathcal{R}$, layer $L$, ratio $r$, prompts $\mathcal{D}$
\State Sample the student's solutions on training problems; keep correct ones $\{y_i\}$
\State $y'_i\gets\mathcal{R}(y_i)$; keep pairs whose content check passes \Comment{Stage 1}
\State $\mathbf{d}\gets\frac1N\sum_i[h_L(y_i)-h_L(y'_i)]$; $\alpha\gets r\|\bar{\mathbf{h}}_T\|/\|\mathbf{d}\|$ \Comment{Stage 2}
\For{each training step} \Comment{Stage 3}
\State Sample rollouts $y\sim p_\theta(\cdot\mid x)$, $x\in\mathcal{D}$
\State Score $y$ with the steered teacher $q_{\alpha\mathbf{d}}$, which adds $\alpha\mathbf{d}$ at layer $L$ (Cal-OPD loss: under each of the views $0,+,-$)
\State Compute the advantage of the OPD loss from these scores (Cal-OPD loss: $A^{\mathrm{cal}}$, Eq.~\ref{eq:cal}) and update $\theta$
\EndFor
\end{algorithmic}
\end{algorithm}

\section{Training and Evaluation Details}
\label{app:training}

Table~\ref{tab:hparams} lists the training and evaluation settings of the two recipes.

\begin{table}[h]
\centering
\footnotesize
\setlength{\tabcolsep}{3pt}
\renewcommand{\arraystretch}{1.12}
\begin{tabular}{lcc}
\toprule
\textbf{Setting} & \textbf{Thinking pairs} & \textbf{Base pair} \\
\midrule
\multicolumn{3}{l}{\textit{Training}} \\
Prompts & DAPO (14{,}050) & MATH (6{,}996) \\
Rollouts / step & $256\times 1$ & $128\times 1$ \\
Max response & 16{,}384 & 4{,}096 \\
Learning rate & $10^{-6}$, cosine & $10^{-5}$, constant \\
Steps & 50 of 100 & 108 (2 epochs) \\
Rollout $T$, top-$p$ & 1.0, 1.0 & 1.0, 1.0 \\
Loss & Cal-OPD, $\lambda{=}5$ & Cal-OPD, $\lambda{=}5$ \\
Steering & layer 8, $r{=}0.245$ & layer 8, $r{=}0.54$ \\
\midrule
\multicolumn{3}{l}{\textit{Evaluation}} \\
Samples / problem & 16 & 8, and greedy \\
$T$, top-$p$ & 0.6, 0.95 & 1.0, 0.8 \\
Max response & 20{,}480 & 8{,}192 \\
\bottomrule
\end{tabular}
\caption{Training and evaluation settings. Appendix~\ref{app:baselines} compares the thinking-pair recipe with that of \citet{he2026calibrating} setting by setting.}
\label{tab:hparams}
\end{table}

Answers are graded with math-verify after the last \texttt{</think>} on the thinking pairs. AIME26 and HMMT26 are the February 2026 contests (30 and 33 problems, from MathArena). Thinking-pair runs follow the 100-step cosine schedule and are evaluated at the step-50 checkpoint, which halves the cost of each run; at step 100, our Cal-OPD on the first pair scores as at step 50 (Appendix~\ref{app:baselines}, (v)).

\paragraph{Prompts.} On the thinking pairs every method uses Cal-OPD's system prompt in training and evaluation: ``You are a helpful math assistant. Please solve the math problem. You must enclose your final answer exactly within \textbackslash boxed\{\}.'' The two Cal-OPD views place one of the verifier sentences of \citet{he2026calibrating}, followed by a blank line, at the start of the user turn before the problem: ``A gold-standard verifier has judged that the following solution reaches the correct final answer. The reasoning is rigorous, coherent, and mathematically sound.'' and ``A gold-standard verifier has judged that the following solution does not reach the correct final answer. The reasoning is flawed, incoherent, and mathematically unreliable.'' The teacher-prompt instruction of Table~\ref{tab:ablation} is appended to the teacher's system message after a blank line: ``In your thinking, write `Let me' instead of `Let's', begin a sentence that draws a conclusion with `Therefore,' instead of `So', and begin a contrasting sentence with `However,' instead of `But'.''

\paragraph{Cost.} \method leaves the student's training unchanged and adds a hook to the teacher's forward pass. On 8 H20 GPUs, 50 training steps take 8.22 h for OPD, 8.04 h for Cal-OPD, and 8.16 h for \method on the first pair, and 11.10, 10.73, and 12.53 h on the second, where \method's training responses are 17\% longer; per token, \method costs within 2\% of Cal-OPD on every component of the step. Building the direction samples one solution of the student on each of 1{,}500 DAPO problems, about six training steps' worth of rollouts, and runs one teacher forward pass over each of the 798 kept solutions and each of their rewrites; choosing $r$ adds the teacher readings of Appendix~\ref{app:rewrite}.

\section{Baselines and Reproduction}
\label{app:baselines}

\paragraph{Baselines.} All baselines are ports into the same verl trainer, with the settings of Appendix~A.6 of \citet{he2026calibrating} where that paper lists them.
TA-OPD keeps the top-16 support and 10\% of tokens.
ExOPD uses the advantage $\lambda(l_T-l_0)-(l_S-l_0)$ with $l_0$ the frozen initial student and $\lambda=1.25$, with full fine-tuning where \citet{he2026calibrating} used LoRA.
EOPD adds a forward KL to the teacher's top-16 at positions where the entropy of its top-17 is at least 0.8.
Uni-OPD uses 16 prompts with 16 rollouts per step, balances correct and incorrect trajectories within each group, and shifts the per-token advantage when the class-mean gap is below 0.4.
Privileged-OPD places a correct reference solution, with Cal-OPD's positive solution sentence, before the problem in the teacher's input; 12{,}669 of our 14{,}050 training problems (90.2\%) have a correct Qwen3-4B-Instruct-2507 solution, and the others keep the plain teacher view.
Lightning OPD 2.0 refits its token and context tables on one 16K rollout of the thinking student per training prompt and applies the residualized advantage on-policy; the original trains on frozen replays of an SFT reference, and in our refit the share of tokens with a disagreement above one nat changes little (11.8\% before and 11.7\% after residualization), so our port may understate the method.
On the base pair the exemplar prompt prepends two student-written solutions to the teacher's input, Mix Distillation routes each prompt to the 4B-Base teacher with probability 0.2 and otherwise to Qwen3-1.7B-Base, and cold-start SFT fine-tunes the student on the teacher's correct samples before OPD.

\begin{table}[!t]
\centering
\footnotesize
\setlength{\tabcolsep}{3pt}
\renewcommand{\arraystretch}{1.0}
\begin{tabular}{lll}
\toprule
\textbf{Setting} & \textbf{\citeauthor{he2026calibrating}} & \textbf{Ours} \\
\midrule
\multicolumn{3}{l}{\textit{Data and framework}} \\
Prompts & 15{,}560 DAPO$^a$ & 14{,}050 DAPO$^b$\,$\dagger$ \\
System prompt & not stated & theirs$^e$\,$\ddagger$ \\
Framework & verl, 4+4 H20 & verl 0.8.0, same \\
\midrule
\multicolumn{3}{l}{\textit{Optimizer}} \\
Optimizer & AdamW & same \\
Weight decay & 0.01 & same \\
Learning rate & $10^{-6}$, cosine & same \\
Warmup & none & same \\
Gradient clip & 1.0 & same \\
\midrule
\multicolumn{3}{l}{\textit{Training loop}} \\
Training steps & 100 & 100, eval.\ at 50\,$\dagger$ \\
Max prompt & 2{,}048 & 1{,}024\,$\dagger$ \\
Max response & 16{,}384 & same \\
Rollout $T$, top-$p$ & 1.0, 1.0 & same \\
Trajectories / step & 256, 1 per prompt & same \\
PPO epochs & 1 & same \\
Mini-batch & 256 & same \\
Micro-batch & dynamic & same \\
Entropy coef., KL & 0, disabled & same \\
Estimator & GRPO & same \\
\midrule
\multicolumn{3}{l}{\textit{Distillation loss}} \\
Advantage & k1, all tokens & same \\
Policy loss & REINFORCE & PPO, ratio 1$^c$ \\
Aggregation & $\frac1T\sum_t$ per sequence & same \\
Loss max clamp & 10 & same \\
Task reward & not stated & none\,$\ddagger$ \\
Teacher top-$k$ & 16 & same where used \\
Chunk sizes$^d$ & 1{,}024 / 128 & none \\
Cal-OPD $\lambda$ & 5 & same \\
\midrule
\multicolumn{3}{l}{\textit{Evaluation}} \\
Samples, $T$, top-$p$ & 16, 0.6, 0.95 & same \\
Max response & 20{,}480 & same \\
\bottomrule
\end{tabular}
\caption{Thinking-pair recipe of \citet{he2026calibrating} (their Section~4.1 and Table~10) and ours; $\dagger$ marks a difference and $\ddagger$ a setting their paper does not state. $^a$The DAPO-17K problems that Qwen3-235B-A22B-Instruct-2507 solves. $^b$The English prompts of deduplicated DAPO-Math-17K, unfiltered. $^c$verl's PPO surrogate with one update per batch, so the importance ratio is 1 and the gradient equals REINFORCE's. $^d$Tokens per forward pass, which their paper describes as a trade-off between memory and throughput. $^e$The system prompt of their analysis rollouts (their Appendix~A.2).}
\label{tab:recipe}
\end{table}

\begin{table*}[t]
\centering
\footnotesize
\setlength{\tabcolsep}{12pt}
\input{tables/tab_repro.tex} 
\caption{Six-benchmark means of \citet{he2026calibrating} (Table 3) and of our runs (trained rows: means over seeds).}
\label{tab:repro}
\end{table*}

\begin{table*}[t]
\centering
\footnotesize
\setlength{\tabcolsep}{5pt}
\input{tables/tab_reciperun.tex} 
\caption{The first thinking pair in our recipe and in the recipe that \citet{he2026calibrating} state, with verl's correctness reward added to the loss (avg@16, \%, seed 42). The subscript of \method gives the change from Cal-OPD in the same recipe; the initial student, in gray, is the starting checkpoint of every row. Ther.\ and But count \emph{Therefore/Thus/Hence} and \emph{But} per 10K characters of the thinking span of the first MATH-500 response per problem.}
\label{tab:reciperun}
\end{table*}

\paragraph{Recipe.} Table~\ref{tab:recipe} lists the shared training and evaluation settings that \citet{he2026calibrating} state for the thinking pairs (their Section~4.1 and Table~10) next to ours. All methods, ours and the baselines, share our recipe, which uses the official OPD trainer of verl v0.8.0 and matches theirs in the optimizer, the learning-rate schedule, the batch layout, the loss and its clamp, and the evaluation protocol.

\paragraph{Reproduced numbers.} Table~\ref{tab:repro} compares the six-benchmark means; the initial students and the teachers match, and the trained rows other than Privileged-OPD are 3 to 12 points lower on both pairs. The following observations bear on where the gap comes from. (i) The evaluation and the training loop reproduce published numbers: the initial students, the teachers, and Privileged-OPD, a trained row, are within \nOneReproMaxDiff{} points of the published means on the first pair and within \nTwoReproMaxDiff{} on the second. (ii) Cal-OPD gains \nOneOursCalGain{} points over OPD in our runs against \nOnePubCalGain{} published on the first pair, and \nTwoOursCalGain{} against \nTwoPubCalGain{} on the second. (iii) Run-to-run variation is far below the gap: over training seeds 42, 123, and 456 the standard deviations of the six-benchmark means lie between \nSeedSdMin{} and \nSeedSdMax{} points (Appendix~\ref{app:seeds}). (iv) Our OPD student lengthens its thinking as theirs does: in a 100-step OPD run the mean training response grows from 9.9K to 11.7K tokens, against 9.8K to 11.8K in their paper. The accuracy our students lose is in responses that do not finish within the 20{,}480-token budget, which carry no answer: on AIME24, \nOneOpdFin\% of the OPD student's responses finish, against \nOneInitFin\% of the initial student's (Table~\ref{tab:phenomenon}). (v) The checkpoint does not explain the gap: evaluated at step 100, our Cal-OPD on the first pair scores as at step 50 (Avg4 59.8 against 60.0).

\paragraph{Unmatched settings.} Table~\ref{tab:recipe} marks three differences and two unstated settings. Their training prompts keep the 90.2\% of DAPO-17K problems that a stronger model solves, and ours are unfiltered. Our prompt-length cap of 1{,}024 tokens removes 8 of the 14{,}050 prompts. We evaluate at step 50 of the 100-step schedule, which (v) shows does not lower Cal-OPD. Their paper gives a system prompt for its analysis rollouts and does not state the one used in distillation; all our runs use that prompt in training and evaluation. The OPD trainer of verl adds the 0/1 correctness reward to the distillation loss by default; their paper does not state this setting, and all runs of our recipe, including every run in the body, use the distillation loss alone.

\paragraph{Their recipe with the correctness reward.} We also train OPD, Cal-OPD, and \method{} on the first pair with their filter of training problems, their prompt cap, and their evaluation step, and with verl's correctness reward added to the loss. The training prompts are the \nRecipeKept{} of our 14{,}050 problems (\nRecipeShare\%) that Qwen3-235B-A22B-Instruct-2507 solves in one sample with the settings of their Appendix~A.2, the prompt cap is 2{,}048 tokens, and the students are evaluated at step 100. Table~\ref{tab:reciperun} gives the six benchmarks at seed 42. OPD and Cal-OPD score \nRecipeOpd{} and \nRecipeCal{}, close to their \nRecipeOpdOurs{} and \nRecipeCalOurs{} in our recipe, and \method{} scores \nRecipeOurs{}; it is above Cal-OPD on every benchmark and above the initial student on five of the six benchmarks. The wording is close to that in our recipe: the \method student keeps \nRecipeThrOurs{} \emph{Therefore/Thus/Hence} per 10K characters, and the students of OPD and Cal-OPD keep \nRecipeThrOpd{} and \nRecipeThrCal{}.
The answers to RQ1 and RQ3 are therefore the same under both recipes: steering the teacher improves Cal-OPD, and the student keeps more of its own style.

\paragraph{Basis of the comparisons.} Our runs reproduce the published initial students, teachers, and Privileged-OPD (i), and our OPD student's thinking grows as theirs does (iv). The other gaps exceed the variation between training seeds (iii) and remain on the first pair under their recipe with the correctness reward (Table~\ref{tab:reciperun}); the pools of training problems differ, and several settings remain unspecified in their paper. The effect of steering is measured by comparing \method with Cal-OPD under identical settings at paired seeds; it is positive at every seed on both thinking pairs in our recipe (Tables~\ref{tab:thinkseeds} and~\ref{tab:boot}) and in the first-pair runs of Table~\ref{tab:reciperun} with the correctness reward.

\section{A Second Set of Runs and Other Teacher Directions}
\label{app:second}

\begin{table*}[t]
\centering
\footnotesize
\setlength{\tabcolsep}{5pt}
\input{tables/tab_second.tex} 
\caption{The second set of runs on Qwen3-4B-Thinking-2507 $\rightarrow$ Qwen3-1.7B (avg@16, \%, step 50, seed 42). Avg4 is the mean of the four benchmarks. Among the trained students, \textbf{bold} marks the best and \underline{underline} the second best in each accuracy column. Ther.\ and But count \emph{Therefore/Thus/Hence} and \emph{But} per 10K characters of the thinking span of the first MATH-500 response per problem.}
\label{tab:second}
\end{table*}

Before the runs of Table~\ref{tab:main}, we trained the first thinking pair in a second set of runs.
The recipe is that of Section~\ref{sec:setup}: Cal-OPD's system prompt, the 14{,}050 DAPO-Math prompts, 256 rollouts per step, 16{,}384-token responses, the 100-step cosine schedule evaluated at step 50, and avg@16 evaluation at 20{,}480 tokens.
Table~\ref{tab:second} reports them.

\paragraph{The main comparison.}
In this set \method reaches a four-benchmark mean of \nSecOursFour{} and a six-benchmark mean of \nSecOursAvg{}, against \nSecCalFour{} and \nSecCalAvg{} for Cal-OPD, \nSecOpdFour{} and \nSecOpdAvg{} for OPD, and \nSecInitFour{} and \nSecInitAvg{} for the initial student; the style instruction in the teacher's prompt reaches \nSecInstrFour{} and \nSecInstrAvg{}.
The wording follows Table~\ref{tab:main}: the \method student keeps \nSecOursThr{} \emph{Therefore/Thus/Hence} per 10K characters, and the others in this block 1.7 to 2.6.
An independent set of runs thus gives the same answers to RQ1 and RQ3 as Table~\ref{tab:main}.

\paragraph{Other teacher directions.}
Four further runs keep the Cal-OPD loss and steer the teacher along other directions, which also differ from \method in layer, steered positions, or strength.
The whole-trace direction is the teacher's mean layer-8 state on the student's correct solutions minus that on its own correct solutions of the same problems, added at every position at $r=0.49$.
The SEAL direction \citep{chen2025seal} is built from the teacher's own solutions: its mean state at the output of layer 25, SEAL's relative depth, at the paragraph breaks that open a re-check or a switch of method minus that at the other paragraph breaks; it is subtracted at the paragraph breaks of the thinking span with SEAL's default coefficient of 1, which gives a vector of 0.41 times the mean state norm.
The same direction is also applied only at the paragraph breaks after the response first states its final answer.
The decision direction is the teacher's layer-27 state at paragraph starts where the student commits to an answer or switches method minus where it re-checks, read on the student's first-step rollouts; it is added at every thinking position with a strength that rises linearly from zero at token 8{,}192 to $r=0.49$ at token 16{,}384.
These runs reach four-benchmark means of \nSecSealFour{} (SEAL), \nSecPostFour{} (after the answer), and \nSecRampFour{} (decision direction), against \nSecOursFour{} for \method and \nSecCalFour{} for Cal-OPD.
Their students take the teacher's connectives (\nSecSealThr{} to \nSecRampThr{} per 10K characters), and the SEAL student re-checks least (\emph{Wait} \nSecSealWait{}, against \nSecCalWait{} under Cal-OPD and \nSecOursWait{} under \method).
For RQ4, these runs agree with the ablation of Table~\ref{tab:ablation}: a direction for a reasoning behavior changes that behavior while the student still takes on the teacher's connectives, and the direction that keeps the student's connectives and gives the highest accuracy is the one estimated from content-matched rewrites.

\paragraph{The whole-trace direction at $r=0.49$.}
With this direction the student's training accuracy falls from step 30 on, and its four-benchmark mean ends at \nSecWholeFour{}.
In its training rollouts the share of closed thinking spans whose last 1{,}500 characters contain a guessing phrase (\emph{Given the time constraints}, \emph{I'll go with}, \emph{not sure}) rises from 7.6\% at the first three steps to 28.8\% at steps 36--48 (decision-direction run 7.9\%; the teacher writing on its own 2.5\%).
On 200 such closures from steps 36--48, the steered teacher's mean k1 on the guessing sentence rises from $-0.735$ to $-0.371$ per token, and on the other thinking tokens from $-0.382$ to $-0.217$; relative to the other tokens, the whole-trace direction lifts the guessing sentences by 0.199 nats per token and the content-matched direction at $r=0.245$ by 0.021.
Guessing closures are more frequent in the student's traces than in the teacher's, so a direction built from the two models' own traces carries them, and the teacher steered with it penalizes them less.
Writing on its own on 512 DAPO problems, the teacher steered with this direction solves 52.3\%, against 65.0\% unsteered and 65.8\% under the content-matched direction.
This is the bias of the set difference in Proposition~\ref{prop:estimator} seen in training, and it is why the first stage of \method rewrites the student's own solutions.

\section{Base Pair: Second Teacher and k1 Loss}
\label{app:base}

\begin{table*}[t]
\centering
\footnotesize
\setlength{\tabcolsep}{4.2pt}
\input{tables/tab_base_ablation.tex} 
\caption{Base pair with student Qwen3-0.6B-Base under the Qwen3-4B-Base and Qwen3-8B-Base teachers; the shaded rows are \method and the gray rows the teachers. The middle row of each block replaces the Cal-OPD loss of \method by the k1 loss.}
\label{tab:baseabl}
\end{table*}

Table~\ref{tab:baseabl} gives the base pair with the Qwen3-8B-Base teacher and with the k1 loss.
With the Cal-OPD loss replaced by the k1 loss, the content-matched direction reaches \nBaseKone{} against \nBaseOpd{} for OPD with the 4B-Base teacher and \nBaseKoneEight{} against \nBaseOpdEight{} with the 8B-Base teacher, so the direction lifts the student under either loss.
With the 8B-Base teacher, \method reaches \nBaseOursEight{}.
For RQ2, the gain of the direction carries over to base models, to a style that is a layout, and to a larger teacher.
On this pair the k1 loss gives the higher accuracy of the two: it trains on the whole advantage of the steered teacher, and the Cal-OPD loss gives zero advantage inside its band (Proposition~\ref{prop:cal}).
On held-out MATH problems the accuracy of the 4B-Base teacher steered at $r=0.54$ rises from 67.8\% to 86.0\% as it writes in the student's layout.

\section{Base Pair over Three Seeds and One-Epoch Controls}
\label{app:baseseeds}

\begin{table*}[t]
\centering
\footnotesize
\setlength{\tabcolsep}{6pt}
\input{tables/tab_base_seeds.tex} 
\caption{Base-pair rows over seeds 42, 123, and 456 (step 108; mean and standard deviation; the initial student is evaluated once). The steered rows use the set-difference direction with the k1 loss, the first form of our direction.}
\label{tab:baseseeds}
\end{table*}

\begin{table}[h]
\centering
\footnotesize
\setlength{\tabcolsep}{2.7pt}
\input{tables/tab_base_epoch1.tex} 
\caption{One-epoch controls on the base pair (step 54, avg@8, \%; mean with standard deviation as subscript). Dev is a set of 500 MATH training problems of levels 1--4 held out from training.}
\label{tab:baseepoch}
\end{table}

Table~\ref{tab:baseseeds} repeats rows of Table~\ref{tab:base} over three seeds.
Every baseline with the 4B-Base teacher stays at or below 33.3 on MATH-500, and the set-difference direction with the k1 loss reaches 42.7 with the 4B-Base teacher and 43.5 with the 8B-Base teacher.
The gain is several times the standard deviation over seeds under both teachers, so the gain from steering the teacher on the base pair holds across training seeds.

Table~\ref{tab:baseepoch} trains for one epoch to separate the parts of the set-difference direction $d$.
Let $c$ be the teacher's mean state on the student's correct training solutions minus that on its incorrect ones, computed within each MATH level and averaged over levels.
Removing the $c$ component from $d$, rescaled to the norm of $d$, keeps \nEpPerp{} of the \nEpSet{} that $d$ reaches; $c$ alone, at the same norm, reaches \nEpConly{}, a random direction \nEpRand{}, and no direction \nEpPlain{}.
A BiPO direction \citep{cao2024personalized}, optimized on the same problems with the student's correct solution preferred over the teacher's, reaches \nEpBipo{}.
Most of the gain therefore remains when the component linked to correctness is removed, which supports reading $d$ as a style direction.
The accuracy also follows how much of the teacher's layout the student takes on: at seed 42 the student writes \nEpStepPlain{} ``Step $N$:'' headings per 10K characters under OPD, \nEpStepRand{} under the random direction, and \nEpStepSet{} under $d$, the order of their accuracy.
On this pair a random direction already disturbs the teacher's layout, and the estimated direction does so more fully and gains more, in line with the claim of Section~\ref{sec:phenomenon} that OPD transfers the teacher's style along with its content.
Raising the teacher's temperature to 1.2, which flattens its preferences without steering, lowers MATH-500 to \nEpTemp{}; at 1.5 and 2.0 training collapses: no greedy MATH-500 response stops within 8{,}192 tokens (accuracy 2.6\% and 2.0\%).

\begin{table*}[t]
\centering
\footnotesize
\setlength{\tabcolsep}{8pt}
\input{tables/tab_general.tex} 
\caption{General ability after math distillation (GPQA-Diamond and MMLU-Pro accuracy, IFEval prompt-level strict; \%), seed 42. Among the distilled students, \textbf{bold} marks the best and \underline{underline} the second best in each column.}
\label{tab:general}
\end{table*}

\begin{table*}[t]
\centering
\footnotesize
\setlength{\tabcolsep}{6pt}
\input{tables/tab_think_seeds.tex} 
\caption{Six-benchmark mean (avg@16, \%) of every trained row of Table~\ref{tab:main} at training seeds 42, 123, and 456, and their mean with the standard deviation over seeds as subscript.}
\label{tab:thinkseeds}
\end{table*}

\begin{table*}[t]
\centering
\footnotesize
\setlength{\tabcolsep}{8pt}
\input{tables/tab_boot.tex} 
\caption{Differences of the six-benchmark mean between \method and each row over training seeds 42, 123, and 456, with 95\% percentile intervals from 10{,}000 bootstrap samples. Each sample draws three training seeds with replacement, the same for both methods since a seed fixes the order of the training prompts, and draws the problems of each benchmark with replacement; the initial student is evaluated once.}
\label{tab:boot}
\end{table*}

\begin{table*}[t]
\centering
\footnotesize
\setlength{\tabcolsep}{8pt}
\input{tables/tab_paired.tex} 
\caption{Differences of the six-benchmark mean between \method and each row at seed 42, with per-problem standard errors. SE$_\text{dec}$ keeps the problems fixed and measures the sampling noise of the 16 responses per problem; SE$_\text{prob}$ also resamples problems. Benchmark standard errors combine as $\sqrt{\sum_b \mathrm{SE}_b^2}/6$.}
\label{tab:paired}
\end{table*}

\begin{table*}[t]
\centering
\footnotesize
\setlength{\tabcolsep}{5pt}
\input{tables/tab_ablation_seeds.tex} 
\caption{The ablations of Table~\ref{tab:ablation}: the six-benchmark mean (avg@16, \%) at each training seed, the difference between \method and each variant over the three seeds with its interval as in Table~\ref{tab:boot}, and the difference at seed 42 with its standard errors as in Table~\ref{tab:paired}.}
\label{tab:ablationseeds}
\end{table*}

\begin{table*}[t]
\centering
\footnotesize
\setlength{\tabcolsep}{7pt}
\input{tables/tab_phenomenon.tex} 
\caption{Wording and length of the thinking students under OPD. Avg.\ is the six-benchmark mean, with OPD's change from the initial student as subscript; wording is counted per 10K characters of the MATH-500 responses; the last two columns give the mean AIME24 response length and the share of responses that finish within 20{,}480 tokens. OPD rows are means over three seeds.}
\label{tab:phenomenon}
\end{table*}

\begin{table*}[t]
\centering
\footnotesize
\setlength{\tabcolsep}{6pt}
\input{tables/tab_budget.tex} 
\caption{The seed-42 students of the thinking pairs on AIME24, AIME25, AIME26, and HMMT26 at two token budgets, sampled as in Table~\ref{tab:main}. The first five columns give avg@16 at 38{,}912 tokens, the next the four-benchmark mean at the 20{,}480 tokens of Table~\ref{tab:main}, and the last two the share of responses that finish within each budget.}
\label{tab:budget}
\end{table*}

\begin{table*}[t]
\centering
\footnotesize
\setlength{\tabcolsep}{7pt}
\input{tables/tab_delta.tex} 
\caption{Burrows' Delta between each student's MATH-500 word use and that of the initial student or the teacher, over the 150 most frequent words of each thinking pair that the rewrite rules leave untouched (Appendix~\ref{app:delta}); lower is closer. Trained rows are means over three seeds, and the standard deviation over seeds is at most \nDeltaSdMax{}.}
\label{tab:delta}
\end{table*}

\begin{table*}[t]
\centering
\footnotesize
\setlength{\tabcolsep}{2.6pt}
\input{tables/tab_plugin.tex} 
\caption{Other OPD methods with the direction of \method on Qwen3-4B-Thinking-2507 $\rightarrow$ Qwen3-1.7B (avg@16, \%, seed 42). Each ``+ Style-Matched Direction'' row and the \method row, which is Cal-OPD with the direction, give the method above them with the teacher steered as in \method, and their subscript gives the change from that method. Ther.\ and But count \emph{Therefore/Thus/Hence} and \emph{But} per 10K characters of the thinking span of the first MATH-500 response per problem, as in Table~\ref{tab:second}.}
\label{tab:plugin}
\end{table*}

\section{Cross-Family Pair}
\label{app:xfam}

On DeepSeek-R1-Distill-Qwen-14B $\rightarrow$ Qwen2.5-3B-Instruct, the cross-backbone pair of \citet{wang2026teachability}, with the teacher reading the student's response as an answer, OPD over three seeds lowers MATH-500 avg@8 from 65.7 to 62.3, a drop that \citet{wang2026teachability} also report on this pair, and TA-OPD lowers it to 59.8. The student takes the teacher's headings: ``Final Answer'' appears in 0.71 of its solutions after OPD against 0.06 before and 0.63 in the teacher's; it drops its own ``we need'' (0.97 $\rightarrow$ 0.41 per solution) and ``Thus'' (0.78 $\rightarrow$ 0.09) and adds ``Let's'' (0.38 $\rightarrow$ 0.85) and ``\#\#\#'' headings (0.64 $\rightarrow$ 2.42).
The observation that motivates \method, a student that takes on its teacher's style as its accuracy falls, thus also appears when the two models come from different families.

\section{General Ability}
\label{app:general}

Table~\ref{tab:general} evaluates the thinking students outside mathematics on GPQA-Diamond \citep{rein2024gpqa}, MMLU-Pro \citep{wang2024mmlupro}, and IFEval \citep{zhou2023ifeval}.
On the first pair the \method student scores highest of the ten rows on all three (39.71, 58.28, 69.64 against 38.32, 58.00, 68.44 for the initial student), and on the second pair every distilled student loses GPQA-Diamond accuracy, \method the least (51.89 against 54.55).
OPD students also fail to give an answer more often (MMLU-Pro 3.97\% of questions for OPD, 1.38\% for \method, 1.04\% for the initial student on the first pair), in line with the longer thinking of Section~\ref{sec:phenomenon}.
Compared with Cal-OPD, the direction raises GPQA-Diamond by \nOneGpqaOverCal{} and \nTwoGpqaOverCal{} points and IFEval on both pairs, and MMLU-Pro rises on the first pair and stays within 0.1 points on the second.
The gain of RQ1 on mathematics thus comes with general ability at or above the level of Cal-OPD.

\section{Seeds and Per-Problem Intervals}
\label{app:seeds}

Tables~\ref{tab:thinkseeds} and~\ref{tab:ablationseeds} give every trained row of Tables~\ref{tab:main} and~\ref{tab:ablation} at each of the three training seeds.
The seed sets the order of the training prompts and with it the student's rollouts; evaluation is the same at every seed.
\method has the highest six-benchmark mean of the distilled students of Table~\ref{tab:main} at every seed on both pairs.
Tables~\ref{tab:boot} and~\ref{tab:ablationseeds} give the difference between \method and each of these rows over the three seeds, with an interval from a bootstrap that resamples the training seeds and the problems of each benchmark; against every baseline the interval lies above zero on both pairs.
The answer to RQ1 therefore holds under resampling of both the training runs and the problems.

For RQ4, the intervals of Table~\ref{tab:ablationseeds} lie above zero for the variants that replace the direction, the steering, or the loss, and for the weaker strength $r=0.12$: each of these decisions contributes to the accuracy of \method.
The remaining variant, $r=0.49$, keeps the content-matched direction at twice the strength and comes closest to \method, at \nBootRhigh{}, so the accuracy varies little between the two strengths while the wording follows the strength (Table~\ref{tab:ablation}).

At seed 42, Tables~\ref{tab:paired} and~\ref{tab:ablationseeds} give the difference between \method and every other student row of Tables~\ref{tab:main} and~\ref{tab:ablation} with two standard errors computed from the per-problem scores of the 16 responses.
These errors cover the evaluation and leave out the variation between training runs, which the scores at the three seeds show.

\section{Wording and Length under OPD}
\label{app:phenomenon}

Table~\ref{tab:phenomenon} gives the readings behind Section~\ref{sec:phenomenon}: on both thinking pairs the OPD student moves to the teacher's rates of every counted word, writes longer AIME24 responses, and finishes within the budget less often.
Table~\ref{tab:budget} evaluates the seed-42 students of both thinking pairs again with 38{,}912 tokens.
With the longer budget OPD gains \nOneLongOpdGain{} and \nTwoLongOpdGain{} points on the four-benchmark mean, the largest gain among the four rows, and \method has the highest mean on both pairs, \nOneLongOurs{} and \nTwoLongOurs{} against \nOneLongInit{} and \nTwoLongInit{} for the initial student.
On the second pair we also evaluate the students of training seeds 123 and 456 with 38{,}912 tokens: their four-benchmark means are \nTwoLongOursSb{} and \nTwoLongOursSc{} for \method, \nTwoLongCalSb{} and \nTwoLongCalSc{} for Cal-OPD, and \nTwoLongOpdSb{} and \nTwoLongOpdSc{} for OPD, so \method stays above Cal-OPD and OPD at each of the three seeds.
The longer budget thus returns the part of OPD's loss that comes from length, and the gain of \method over Cal-OPD, \nOneLongOverCal{} and \nTwoLongOverCal{} points at 38{,}912 tokens and seed 42, remains when most responses finish: the answer to RQ1 holds at both budgets.

\section{Overall Word Use}
\label{app:delta}

Table~\ref{tab:delta} compares the students' overall word use with Burrows' Delta \citep{burrows2002delta}, computed over words that no rewrite rule touches.
For each thinking pair we take the first MATH-500 sample per problem of every row and training seed, the whole response with its thinking, and split it into lowercase alphabetic words, LaTeX command names included.
We drop the nine words that the rules of Appendix~\ref{app:rewrite} remove or insert (\emph{therefore}, \emph{thus}, \emph{hence}, \emph{however}, \emph{so}, \emph{but}, \emph{let}, \emph{me}, \emph{let's}) and single letters other than \emph{a} and \emph{i}, and keep the 150 most frequent remaining words of the pair.
Each word's relative frequency in a response is standardized over all responses of the pair, a row's profile is the mean standardized frequency over its 500 responses, and the Delta between two rows is the mean absolute difference of their profiles over the 150 words.
Every trained baseline lies closer to the teacher than the initial student does, at \nOneDeltaLow{} to \nOneDeltaBest{} on the first pair against \nOneDeltaInit{}, and at \nTwoDeltaLow{} to \nTwoDeltaBest{} on the second against \nTwoDeltaInit{}.
\method is the farthest from the teacher on both pairs, at \nOneDeltaOurs{} and \nTwoDeltaOurs{}, and on the second pair it is also the closest to the initial student, at \nTwoDeltaOursInit{} against at least \nTwoDeltaMinInit{} for every other trained row.
None of these words is edited by a rule, so the direction estimated from a few rewritten connectives acts on the student's style beyond them; this is the evidence for RQ3 behind our third contribution, that the student keeps more of its own writing style: on both thinking pairs its word use stays farther from the teacher's than under any baseline.

\section{The Direction with Other OPD Methods}
\label{app:plugin}

The direction changes only the teacher's forward pass, so it can be added to OPD methods whose teacher scores the student's rollouts during training.
On the first thinking pair we add it, at the layer and strength of \method, to TA-OPD, ExOPD, EOPD, Uni-OPD, and Privileged-OPD, keep their settings of Appendix~\ref{app:baselines}, and train each once at seed 42.
TA-OPD and EOPD take the teacher's top-$K$ from the steered forward pass, and Privileged-OPD's teacher is steered at the positions of the reference solution as well.
Table~\ref{tab:plugin} reports these runs with the seed-42 baselines.
The direction raises the six-benchmark mean of every method, by \nPlugGainMin{} to \nPlugGainMax{} points, and each steered run lies above all three seeds of its baseline (Table~\ref{tab:thinkseeds}); the highest, \nPlugTop{}, stays below \method at the same seed (\nPlugOurs{}).
With the direction the student keeps more of its connectives under every method: \emph{Therefore/Thus/Hence} lies between \nPlugThrBaseMin{} and \nPlugThrBaseMax{} per 10K characters under the five baselines and between \nPlugThrMin{} and \nPlugThrMax{} with the direction, as Cal-OPD's \nPlugThrCal{} rises to \nPlugThrOurs{} under \method.

The gains come with more finished responses.
The direction raises the share of responses that finish within the budget under all five methods, by \nPlugFinMin{} to \nPlugFinMax{} points over the six benchmarks, and the methods with the largest and the smallest rise, ExOPD and Privileged-OPD, also have the largest and the smallest gain in accuracy (\nPlugGainEx{} and \nPlugGainPriv{} points).
For four of the five the largest gain is on AIME26.
These methods cover the three families of the introduction: TA-OPD and EOPD filter tokens, ExOPD and Uni-OPD change the reward, and Privileged-OPD adds context to the teacher.
That one direction helps all of them supports the limitation we state there, that in each family the teacher scores the student in its own style, and extends the answer to RQ1 from Cal-OPD to other OPD objectives.

%% file: tables/tab_a2.tex
\renewcommand{\arraystretch}{1.0}
\begin{tabular}{lcc cc}
\toprule
& \multicolumn{2}{c}{\textbf{4B-Thinking $\rightarrow$ 1.7B}} & \multicolumn{2}{c}{\textbf{30B-A3B-Thinking $\rightarrow$ 4B}} \\
\cmidrule(lr){2-3}\cmidrule(l){4-5}
\textbf{Teacher} & Corr. & Change, 95\% interval & Corr. & Change, 95\% interval \\
\midrule
Plain teacher & 0.43 & -- & 0.32 & -- \\
\midrule
\cellcolor{oursbg}\textbf{Content-matched direction, $r{=}0.245$} & \cellcolor{oursbg}0.71 & \cellcolor{oursbg}[+0.19, +0.38] & \cellcolor{oursbg}0.75 & \cellcolor{oursbg}[+0.31, +0.55] \\
$r{=}0.12$ & 0.57 & [+0.06, +0.21] & 0.60 & [+0.15, +0.41] \\
$r{=}0.49$ & 0.74 & [+0.21, +0.41] & 0.73 & [+0.28, +0.53] \\
\midrule
Reversed direction & 0.33 & [$-$0.21, 0.00] & 0.36 & [$-$0.10, +0.17] \\
Random direction & 0.53 & [+0.06, +0.13] & 0.35 & [0.00, +0.05] \\
Teacher-prompt instruction & 0.50 & [+0.04, +0.10] & 0.37 & [+0.03, +0.09] \\
Whole-trace direction & 0.60 & [+0.10, +0.24] & -- & -- \\
\bottomrule
\end{tabular}

%% file: tables/tab_repro.tex
\renewcommand{\arraystretch}{1.0}
\begin{tabular}{lcc cc}
\toprule
& \multicolumn{2}{c}{\textbf{4B-Thinking $\rightarrow$ 1.7B}} & \multicolumn{2}{c}{\textbf{30B-A3B-Thinking $\rightarrow$ 4B}} \\
\cmidrule(lr){2-3}\cmidrule(l){4-5}
\textbf{Method} & Published & Ours & Published & Ours \\
\midrule
\textcolor{refgray}{Initial student} & \textcolor{refgray}{49.2} & \textcolor{refgray}{50.22} & \textcolor{refgray}{66.6} & \textcolor{refgray}{67.36} \\
\textcolor{refgray}{Teacher} & \textcolor{refgray}{63.2} & \textcolor{refgray}{63.89} & \textcolor{refgray}{72.5} & \textcolor{refgray}{73.83} \\
\midrule
OPD \citep{agarwal2024onpolicy} & 50.8 & 45.59 & 65.9 & 60.58 \\
ExOPD \citep{yang2026learning} & 51.8 & 41.17 & 67.3 & 55.37 \\
EOPD \citep{jin2026entropy} & 51.9 & 48.10 & 67.1 & 62.18 \\
Uni-OPD \citep{hou2026uniopd} & 50.5 & 46.31 & 67.6 & 60.09 \\
Privileged-OPD \citep{kaur2026rethinking} & 49.3 & 49.60 & 64.0 & 63.16 \\
Cal-OPD \citep{he2026calibrating} & 53.1 & 48.56 & 69.0 & 61.94 \\
\bottomrule
\end{tabular}

%% file: tables/tab_reciperun.tex
\renewcommand{\arraystretch}{1.0}
\begin{tabular}{l*{7}{c}cc}
\toprule
& \multicolumn{7}{c}{\textbf{Accuracy (avg@16, \%)} $\uparrow$} & \multicolumn{2}{c}{\textbf{Wording}} \\
\cmidrule(lr){2-8}\cmidrule(l){9-10}
\textbf{Method} & MATH-500 & AIME24 & AIME25 & AMC23 & AIME26 & HMMT26 & \textbf{Avg.} & \emph{Ther.} & \emph{But} \\
\midrule
\textcolor{refgray}{Initial student} & \textcolor{refgray}{90.64} & \textcolor{refgray}{41.88} & \textcolor{refgray}{33.33} & \textcolor{refgray}{80.62} & \textcolor{refgray}{32.50} & \textcolor{refgray}{22.35} & \textcolor{refgray}{50.22} & \textcolor{refgray}{15.35} & \textcolor{refgray}{19.21} \\
\multicolumn{10}{l}{\textit{Our recipe (Table~\ref{tab:recipe}), step 50}} \\
OPD & 89.06 & 32.92 & 29.79 & 76.88 & 27.71 & 18.75 & 45.85 & 1.65 & 5.52 \\
Cal-OPD & 89.94 & 39.58 & 31.46 & 79.06 & 28.54 & 24.43 & 48.84 & 2.03 & 7.94 \\
\cellcolor{oursbg}\textbf{\method (ours)} & \cellcolor{oursbg}90.59 & \cellcolor{oursbg}40.83 & \cellcolor{oursbg}33.54 & \cellcolor{oursbg}84.53 & \cellcolor{oursbg}33.33 & \cellcolor{oursbg}25.00 & \cellcolor{oursbg}51.30\dup{+2.47} & \cellcolor{oursbg}6.99 & \cellcolor{oursbg}9.15 \\
\multicolumn{10}{l}{\textit{Recipe of \citeauthor{he2026calibrating} with the correctness reward, step 100}} \\
OPD & 89.29 & 33.54 & 29.79 & 75.16 & 27.29 & 19.32 & 45.73 & 1.57 & 5.24 \\
Cal-OPD & 89.99 & 36.88 & 31.04 & 78.91 & 30.21 & 23.30 & 48.39 & 1.90 & 7.19 \\
\cellcolor{oursbg}\textbf{\method (ours)} & \cellcolor{oursbg}90.28 & \cellcolor{oursbg}45.62 & \cellcolor{oursbg}36.67 & \cellcolor{oursbg}83.59 & \cellcolor{oursbg}37.29 & \cellcolor{oursbg}26.14 & \cellcolor{oursbg}53.26\dup{+4.88} & \cellcolor{oursbg}7.45 & \cellcolor{oursbg}9.60 \\
\bottomrule
\end{tabular}

%% file: tables/tab_second.tex
\renewcommand{\arraystretch}{1.0}
\begin{tabular}{l*{5}{c}cc}
\toprule
& \multicolumn{5}{c}{\textbf{Accuracy (avg@16, \%)} $\uparrow$} & \multicolumn{2}{c}{\textbf{Wording}} \\
\cmidrule(lr){2-6}\cmidrule(l){7-8}
\textbf{Method} & AIME24 & AIME25 & AMC23 & MATH-500 & \textbf{Avg4} & \emph{Ther.} & \emph{But} \\
\midrule
\textcolor{refgray}{Initial student} & \textcolor{refgray}{38.5} & \textcolor{refgray}{34.0} & \textcolor{refgray}{81.2} & \textcolor{refgray}{90.3} & \textcolor{refgray}{61.00} & \textcolor{refgray}{15.0} & \textcolor{refgray}{18.7} \\
\midrule
OPD \citep{agarwal2024onpolicy} & 36.2 & 29.4 & 75.0 & 89.2 & 57.45 & 1.7 & 5.5 \\
Cal-OPD \citep{he2026calibrating} & 37.7 & 32.5 & 80.0 & 89.8 & 60.00 & 2.1 & 8.1 \\
Teacher-prompt instruction & 37.9 & 32.7 & 80.2 & \underline{90.1} & 60.23 & 2.6 & 8.6 \\
\cellcolor{oursbg}\textbf{\method (ours)} & \cellcolor{oursbg}\textbf{41.9} & \cellcolor{oursbg}\textbf{33.1} & \cellcolor{oursbg}\underline{83.0} & \cellcolor{oursbg}\textbf{90.7} & \cellcolor{oursbg}\textbf{62.17} & \cellcolor{oursbg}7.3 & \cellcolor{oursbg}9.6 \\
\midrule
\multicolumn{8}{l}{\textit{Other teacher directions, Cal-OPD loss}} \\
Whole-trace direction, $r{=}0.49$ & 24.2 & 24.2 & 68.9 & 86.7 & 50.98 & 4.9 & 9.9 \\
Re-checking direction, SEAL \citep{chen2025seal} & 36.2 & 31.2 & 81.9 & 89.3 & 59.66 & 2.1 & 6.5 \\
Re-checking direction after the answer & 37.1 & \textbf{33.1} & 80.8 & 90.0 & 60.24 & 2.1 & 7.2 \\
Decision direction, late positions & \underline{38.3} & \underline{32.9} & \textbf{83.4} & \underline{90.1} & \underline{61.21} & 2.3 & 7.7 \\
\bottomrule
\end{tabular}

%% file: tables/tab_base_ablation.tex
\renewcommand{\arraystretch}{1.0}
\begin{tabular}{l*{5}{c}c}
\toprule
& \multicolumn{5}{c}{\textbf{Sampling (avg@8, \%)} $\uparrow$} & \textbf{Greedy} $\uparrow$ \\
\cmidrule(lr){2-6}\cmidrule(l){7-7}
\textbf{Setting} & MATH-500 & GSM8K & Minerva & OlympiadBench & AMC23 & MATH-500 \\
\midrule
\multicolumn{7}{l}{\textit{Qwen3-4B-Base teacher}} \\
\textcolor{refgray}{Teacher} & \textcolor{refgray}{49.2} & \textcolor{refgray}{72.8} & \textcolor{refgray}{18.0} & \textcolor{refgray}{16.8} & \textcolor{refgray}{21.2} & \textcolor{refgray}{58.4} \\
OPD \citep{agarwal2024onpolicy} & 29.0 & 53.0 & 8.5 & 6.2 & 10.9 & 31.2 \\
Content-matched direction, k1 loss & 42.7 & 60.2 & 11.4 & 12.4 & 20.0 & 44.8 \\
\cellcolor{oursbg}\textbf{\method (Cal-OPD loss)} & \cellcolor{oursbg}37.9 & \cellcolor{oursbg}57.7 & \cellcolor{oursbg}10.0 & \cellcolor{oursbg}11.2 & \cellcolor{oursbg}15.3 & \cellcolor{oursbg}43.2 \\
\midrule
\multicolumn{7}{l}{\textit{Qwen3-8B-Base teacher}} \\
\textcolor{refgray}{Teacher} & \textcolor{refgray}{52.3} & \textcolor{refgray}{81.7} & \textcolor{refgray}{18.0} & \textcolor{refgray}{20.5} & \textcolor{refgray}{23.4} & \textcolor{refgray}{57.6} \\
OPD \citep{agarwal2024onpolicy} & 25.9 & 49.2 & 6.9 & 5.3 & 9.1 & 28.0 \\
Content-matched direction, k1 loss & 42.2 & 60.9 & 10.9 & 12.1 & 17.8 & 46.0 \\
\cellcolor{oursbg}\textbf{\method (Cal-OPD loss)} & \cellcolor{oursbg}38.1 & \cellcolor{oursbg}57.9 & \cellcolor{oursbg}9.3 & \cellcolor{oursbg}11.1 & \cellcolor{oursbg}11.9 & \cellcolor{oursbg}46.0 \\
\bottomrule
\end{tabular}

%% file: tables/tab_base_seeds.tex
\renewcommand{\arraystretch}{1.0}
\begin{tabular}{l*{4}{c}c}
\toprule
& \multicolumn{4}{c}{\textbf{Sampling (avg@8, \%)} $\uparrow$} & \textbf{Greedy} $\uparrow$ \\
\cmidrule(lr){2-5}\cmidrule(l){6-6}
\textbf{Method} & MATH-500 & GSM8K & Minerva & OlympiadBench & MATH-500 \\
\midrule
\textcolor{refgray}{Initial student} & \textcolor{refgray}{30.4} & \textcolor{refgray}{48.2} & \textcolor{refgray}{7.1} & \textcolor{refgray}{7.9} & \textcolor{refgray}{37.8} \\
\midrule
\multicolumn{6}{l}{\textit{Qwen3-4B-Base teacher}} \\
OPD \citep{agarwal2024onpolicy} & 27.9\std{1.1} & 51.1\std{0.7} & 8.3\std{0.1} & 5.9\std{0.4} & 30.5\std{2.8} \\
TA-OPD \citep{wang2026teachability} & 22.0\std{1.1} & 45.0\std{2.1} & 6.4\std{0.5} & 4.3\std{0.6} & 28.2\std{0.7} \\
Lightning OPD 2.0 \citep{wu2026lightning2} & 28.0\std{0.3} & 51.9\std{0.4} & 7.4\std{0.6} & 6.3\std{0.3} & 30.5\std{2.4} \\
Cal-OPD \citep{he2026calibrating} & 29.4\std{1.9} & 48.5\std{3.6} & 7.5\std{0.8} & 8.2\std{0.7} & 27.9\std{2.3} \\
Mix Distillation \citep{li2025small} & 33.3\std{1.2} & 56.1\std{1.1} & 9.2\std{0.7} & 8.6\std{0.3} & 39.0\std{0.5} \\
Exemplar prompt \citep{brown2020language} & 32.2\std{0.7} & 47.7\std{1.5} & 8.0\std{0.2} & 8.8\std{0.8} & 36.1\std{0.6} \\
Cold-start SFT \citep{guo2025deepseekr1} & 26.3\std{0.6} & 49.9\std{1.2} & 7.8\std{0.1} & 5.1\std{0.4} & 28.9\std{1.9} \\
Random direction (k1) & 35.0\std{1.1} & 57.8\std{0.7} & 7.9\std{0.2} & 8.5\std{0.2} & 39.4\std{1.6} \\
Set-difference direction (k1) & 42.7\std{0.5} & 62.1\std{0.7} & 10.7\std{0.9} & 12.9\std{0.4} & 45.7\std{1.4} \\
\midrule
\multicolumn{6}{l}{\textit{Qwen3-8B-Base teacher}} \\
OPD \citep{agarwal2024onpolicy} & 26.8\std{1.0} & 48.7\std{1.0} & 7.1\std{0.2} & 5.2\std{0.1} & 29.9\std{1.7} \\
Set-difference direction (k1) & 43.5\std{0.8} & 64.0\std{0.2} & 10.6\std{0.4} & 14.1\std{0.8} & 46.4\std{0.9} \\
\bottomrule
\end{tabular}

%% file: tables/tab_base_epoch1.tex
\renewcommand{\arraystretch}{1.0}
\begin{tabular}{lccc}
\toprule
& & \multicolumn{2}{c}{\textbf{avg@8 (\%)} $\uparrow$} \\
\cmidrule(l){3-4}
\textbf{Method (k1 loss)} & $n$ & MATH-500 & Dev \\
\midrule
No direction (OPD) & 3 & 27.7\std{0.5} & 40.8\std{1.0} \\
Random direction & 3 & 34.2\std{1.2} & 49.5\std{0.7} \\
Set-difference $d$ & 3 & 43.7\std{0.6} & 60.1\std{1.3} \\
$d$ minus correctness part & 3 & 41.6\std{0.7} & 58.3\std{0.9} \\
Correctness part alone & 3 & 38.9\std{0.5} & 55.5\std{1.7} \\
BiPO direction \citep{cao2024personalized} & 3 & 41.6\std{0.7} & 57.6\std{0.8} \\
Teacher temperature 1.2 & 1 & 23.5 & 36.4 \\
\bottomrule
\end{tabular}

%% file: tables/tab_general.tex
\renewcommand{\arraystretch}{1.0}
\begin{tabular}{lccc ccc}
\toprule
& \multicolumn{3}{c}{\textbf{4B-Thinking $\rightarrow$ 1.7B}} & \multicolumn{3}{c}{\textbf{30B-A3B-Thinking $\rightarrow$ 4B}} \\
\cmidrule(lr){2-4}\cmidrule(l){5-7}
\textbf{Method} & GPQA-D & MMLU-Pro & IFEval & GPQA-D & MMLU-Pro & IFEval \\
\midrule
\textcolor{refgray}{Initial student} & \textcolor{refgray}{38.32} & \textcolor{refgray}{58.00} & \textcolor{refgray}{68.44} & \textcolor{refgray}{54.55} & \textcolor{refgray}{70.95} & \textcolor{refgray}{82.16} \\
\midrule
OPD \citep{agarwal2024onpolicy} & 38.07 & 57.13 & 68.58 & 51.01 & 70.27 & 81.38 \\
TA-OPD \citep{wang2026teachability} & 39.58 & 58.01 & \underline{69.36} & 51.07 & \textbf{70.91} & 81.05 \\
Lightning OPD 2.0 \citep{wu2026lightning2} & 37.06 & 57.27 & 67.84 & -- & -- & -- \\
ExOPD \citep{yang2026learning} & 36.68 & 57.20 & 68.02 & 48.80 & 70.06 & 80.08 \\
EOPD \citep{jin2026entropy} & 38.95 & 57.86 & 67.79 & 51.14 & 70.78 & \textbf{81.98} \\
Uni-OPD \citep{hou2026uniopd} & \underline{39.65} & \underline{58.14} & 68.62 & 49.94 & 70.76 & 80.45 \\
Privileged-OPD \citep{kaur2026rethinking} & 36.43 & 56.57 & 69.04 & \underline{51.39} & 70.40 & 81.24 \\
Cal-OPD \citep{he2026calibrating} & 35.86 & 56.45 & 68.81 & 51.01 & \underline{70.84} & 80.92 \\
\cellcolor{oursbg}\textbf{\method (ours)} & \cellcolor{oursbg}\textbf{39.71} & \cellcolor{oursbg}\textbf{58.28} & \cellcolor{oursbg}\textbf{69.64} & \cellcolor{oursbg}\textbf{51.89} & \cellcolor{oursbg}70.79 & \cellcolor{oursbg}\underline{81.93} \\
\bottomrule
\end{tabular}

%% file: tables/tab_think_seeds.tex
\renewcommand{\arraystretch}{1.0}
\begin{tabular}{lcccc cccc}
\toprule
& \multicolumn{4}{c}{\textbf{4B-Thinking $\rightarrow$ 1.7B}} & \multicolumn{4}{c}{\textbf{30B-A3B-Thinking $\rightarrow$ 4B}} \\
\cmidrule(lr){2-5}\cmidrule(l){6-9}
\textbf{Method} & 42 & 123 & 456 & Mean & 42 & 123 & 456 & Mean \\
\midrule
OPD \citep{agarwal2024onpolicy} & 45.85 & 45.83 & 45.08 & 45.59\std{0.44} & 60.34 & 61.41 & 59.99 & 60.58\std{0.74} \\
TA-OPD \citep{wang2026teachability} & 47.40 & 47.56 & 47.09 & 47.35\std{0.24} & 61.74 & 61.46 & 61.37 & 61.53\std{0.19} \\
Lightning OPD 2.0 \citep{wu2026lightning2} & 45.22 & 45.47 & 45.70 & 45.46\std{0.24} & -- & -- & -- & -- \\
ExOPD \citep{yang2026learning} & 41.72 & 41.14 & 40.65 & 41.17\std{0.53} & 55.69 & 54.83 & 55.59 & 55.37\std{0.47} \\
EOPD \citep{jin2026entropy} & 48.60 & 48.14 & 47.57 & 48.10\std{0.51} & 62.54 & 62.03 & 61.95 & 62.18\std{0.32} \\
Uni-OPD \citep{hou2026uniopd} & 46.57 & 45.92 & 46.44 & 46.31\std{0.34} & 59.95 & 59.69 & 60.62 & 60.09\std{0.48} \\
Privileged-OPD \citep{kaur2026rethinking} & 49.63 & 49.49 & 49.67 & 49.60\std{0.09} & 63.20 & 63.29 & 62.98 & 63.16\std{0.16} \\
Cal-OPD \citep{he2026calibrating} & 48.84 & 48.19 & 48.67 & 48.56\std{0.34} & 62.16 & 61.30 & 62.36 & 61.94\std{0.56} \\
\cellcolor{oursbg}\textbf{\method (ours)} & \cellcolor{oursbg}51.30 & \cellcolor{oursbg}51.13 & \cellcolor{oursbg}51.33 & \cellcolor{oursbg}51.26\std{0.11} & \cellcolor{oursbg}65.50 & \cellcolor{oursbg}65.29 & \cellcolor{oursbg}65.16 & \cellcolor{oursbg}65.32\std{0.17} \\
\bottomrule
\end{tabular}

%% file: tables/tab_boot.tex
\renewcommand{\arraystretch}{1.0}
\begin{tabular}{lcc cc}
\toprule
& \multicolumn{2}{c}{\textbf{4B-Thinking $\rightarrow$ 1.7B}} & \multicolumn{2}{c}{\textbf{30B-A3B-Thinking $\rightarrow$ 4B}} \\
\cmidrule(lr){2-3}\cmidrule(l){4-5}
\textbf{Method} & $\Delta$Avg. & 95\% interval & $\Delta$Avg. & 95\% interval \\
\midrule
Initial student & +1.04 & [$-$0.57, +2.72] & $-$2.04 & [$-$3.67, $-$0.43] \\
OPD \citep{agarwal2024onpolicy} & +5.67 & [+3.80, +7.58] & +4.74 & [+2.95, +6.54] \\
TA-OPD \citep{wang2026teachability} & +3.91 & [+2.20, +5.63] & +3.79 & [+2.30, +5.34] \\
Lightning OPD 2.0 \citep{wu2026lightning2} & +5.80 & [+4.06, +7.71] & -- & -- \\
ExOPD \citep{yang2026learning} & +10.08 & [+7.73, +12.65] & +9.95 & [+7.58, +12.39] \\
EOPD \citep{jin2026entropy} & +3.15 & [+1.54, +4.80] & +3.14 & [+1.74, +4.63] \\
Uni-OPD \citep{hou2026uniopd} & +4.95 & [+3.36, +6.68] & +5.23 & [+3.49, +7.06] \\
Privileged-OPD \citep{kaur2026rethinking} & +1.66 & [+0.49, +2.83] & +2.16 & [+0.48, +3.84] \\
Cal-OPD \citep{he2026calibrating} & +2.69 & [+1.40, +4.05] & +3.38 & [+1.76, +5.04] \\
\bottomrule
\end{tabular}

%% file: tables/tab_paired.tex
\renewcommand{\arraystretch}{1.0}
\begin{tabular}{lccc ccc}
\toprule
& \multicolumn{3}{c}{\textbf{4B-Thinking $\rightarrow$ 1.7B}} & \multicolumn{3}{c}{\textbf{30B-A3B-Thinking $\rightarrow$ 4B}} \\
\cmidrule(lr){2-4}\cmidrule(l){5-7}
\textbf{Method} & $\Delta$Avg. & SE$_\text{dec}$ & SE$_\text{prob}$ & $\Delta$Avg. & SE$_\text{dec}$ & SE$_\text{prob}$ \\
\midrule
Initial student & +1.08 & 0.63 & 0.88 & $-$1.85 & 0.62 & 0.85 \\
OPD \citep{agarwal2024onpolicy} & +5.45 & 0.60 & 1.13 & +5.16 & 0.61 & 1.05 \\
TA-OPD \citep{wang2026teachability} & +3.91 & 0.60 & 0.98 & +3.76 & 0.61 & 0.97 \\
Lightning OPD 2.0 \citep{wu2026lightning2} & +6.09 & 0.59 & 1.13 & -- & -- & -- \\
ExOPD \citep{yang2026learning} & +9.59 & 0.58 & 1.30 & +9.81 & 0.59 & 1.37 \\
EOPD \citep{jin2026entropy} & +2.70 & 0.60 & 0.97 & +2.96 & 0.62 & 0.86 \\
Uni-OPD \citep{hou2026uniopd} & +4.74 & 0.60 & 0.97 & +5.55 & 0.62 & 1.06 \\
Privileged-OPD \citep{kaur2026rethinking} & +1.67 & 0.62 & 0.82 & +2.30 & 0.64 & 1.05 \\
Cal-OPD \citep{he2026calibrating} & +2.47 & 0.62 & 0.85 & +3.34 & 0.63 & 0.87 \\
\bottomrule
\end{tabular}

%% file: tables/tab_ablation_seeds.tex
\renewcommand{\arraystretch}{1.0}
\begin{tabular}{lcccc cc ccc}
\toprule
& \multicolumn{4}{c}{\textbf{Avg.\ at each seed}} & \multicolumn{2}{c}{\textbf{Three seeds}} & \multicolumn{3}{c}{\textbf{Seed 42}} \\
\cmidrule(lr){2-5}\cmidrule(lr){6-7}\cmidrule(l){8-10}
\textbf{Variant} & 42 & 123 & 456 & Mean & $\Delta$Avg. & 95\% interval & $\Delta$Avg. & SE$_\text{dec}$ & SE$_\text{prob}$ \\
\midrule
Random direction & 50.31 & 49.39 & 49.64 & 49.78\std{0.48} & +1.48 & [+0.19, +2.81] & +1.00 & 0.59 & 0.82 \\
Whole-trace direction & 47.00 & 46.95 & 48.07 & 47.34\std{0.63} & +3.92 & [+2.38, +5.50] & +4.30 & 0.59 & 0.86 \\
Teacher-prompt instruction & 50.19 & 48.97 & 49.97 & 49.71\std{0.65} & +1.55 & [+0.25, +2.89] & +1.12 & 0.60 & 0.77 \\
Mask on rewritten tokens & 50.31 & 49.57 & 49.80 & 49.89\std{0.38} & +1.36 & [+0.12, +2.64] & +1.00 & 0.61 & 0.84 \\
k1 loss & 49.26 & 49.55 & 49.05 & 49.29\std{0.25} & +1.97 & [+0.72, +3.32] & +2.04 & 0.60 & 0.93 \\
$r{=}0.12$ & 50.16 & 49.99 & 50.05 & 50.07\std{0.09} & +1.19 & [+0.12, +2.27] & +1.14 & 0.61 & 0.72 \\
$r{=}0.49$ & 50.49 & 50.35 & 50.24 & 50.36\std{0.13} & +0.90 & [$-$0.39, +2.22] & +0.81 & 0.62 & 0.68 \\
\bottomrule
\end{tabular}

%% file: tables/tab_phenomenon.tex
\renewcommand{\arraystretch}{1.0}
\begin{tabular}{lccccccc}
\toprule
\multirow{2}{*}{\textbf{Model}} & \multirow{2}{*}{\textbf{Avg.} $\uparrow$} & \multicolumn{4}{c}{\textbf{Wording per 10K characters}} & \multicolumn{2}{c}{\textbf{AIME24 responses}} \\
\cmidrule(lr){3-6}\cmidrule(l){7-8}
& & \emph{Ther.} & \emph{But} & \emph{Let me} & \emph{Let's} & Tokens & Finished (\%) \\
\midrule
\multicolumn{8}{l}{\textit{Qwen3-4B-Thinking-2507 $\rightarrow$ Qwen3-1.7B}} \\
Initial student & 50.22 & 15.22 & 18.76 & 14.09 & 1.20 & 14{,}660 & 69.6 \\
OPD \citep{agarwal2024onpolicy} & 45.59\ddown{$-$4.63} & 1.69 & 5.46 & 2.18 & 16.38 & 17{,}201 & 38.5 \\
\textcolor{refgray}{Teacher} & \textcolor{refgray}{63.89} & \textcolor{refgray}{2.42} & \textcolor{refgray}{3.63} & \textcolor{refgray}{2.46} & \textcolor{refgray}{11.11} & \textcolor{refgray}{15{,}667} & \textcolor{refgray}{60.2} \\
\midrule
\multicolumn{8}{l}{\textit{Qwen3-30B-A3B-Thinking-2507 $\rightarrow$ Qwen3-4B}} \\
Initial student & 67.36 & 20.37 & 16.76 & 15.43 & 1.07 & 12{,}240 & 80.4 \\
OPD \citep{agarwal2024onpolicy} & 60.58\ddown{$-$6.77} & 1.59 & 4.09 & 0.99 & 15.08 & 14{,}656 & 54.3 \\
\textcolor{refgray}{Teacher} & \textcolor{refgray}{73.83} & \textcolor{refgray}{2.34} & \textcolor{refgray}{3.11} & \textcolor{refgray}{2.33} & \textcolor{refgray}{9.99} & \textcolor{refgray}{14{,}072} & \textcolor{refgray}{77.7} \\
\bottomrule
\end{tabular}

%% file: tables/tab_budget.tex
\renewcommand{\arraystretch}{1.0}
\begin{tabular}{l*{5}{c}ccc}
\toprule
& \multicolumn{5}{c}{\textbf{38{,}912 tokens (avg@16, \%)} $\uparrow$} & \textbf{20{,}480} $\uparrow$ & \multicolumn{2}{c}{\textbf{Finished (\%)}} \\
\cmidrule(lr){2-6}\cmidrule(lr){7-7}\cmidrule(l){8-9}
\textbf{Method} & AIME24 & AIME25 & AIME26 & HMMT26 & \textbf{Avg.} & \textbf{Avg.} & 20{,}480 & 38{,}912 \\
\midrule
\multicolumn{9}{l}{\textit{Qwen3-4B-Thinking-2507 $\rightarrow$ Qwen3-1.7B}} \\
\textcolor{refgray}{Initial student} & \textcolor{refgray}{43.54} & \textcolor{refgray}{37.92} & \textcolor{refgray}{33.96} & \textcolor{refgray}{25.95} & \textcolor{refgray}{35.34} & \textcolor{refgray}{32.51} & \textcolor{refgray}{65.9} & \textcolor{refgray}{96.9} \\
OPD \citep{agarwal2024onpolicy} & 43.12 & 37.29 & 36.25 & 25.19 & 35.46 & 27.29 & 34.8 & 76.3 \\
Cal-OPD \citep{he2026calibrating} & 44.58 & 36.67 & 33.54 & 24.81 & 34.90 & 31.00 & 50.8 & 92.4 \\
\cellcolor{oursbg}\textbf{\method (ours)} & \cellcolor{oursbg}44.38 & \cellcolor{oursbg}38.54 & \cellcolor{oursbg}40.21 & \cellcolor{oursbg}26.52 & \cellcolor{oursbg}37.41 & \cellcolor{oursbg}33.18 & \cellcolor{oursbg}61.9 & \cellcolor{oursbg}97.2 \\
\midrule
\multicolumn{9}{l}{\textit{Qwen3-30B-A3B-Thinking-2507 $\rightarrow$ Qwen3-4B}} \\
\textcolor{refgray}{Initial student} & \textcolor{refgray}{71.67} & \textcolor{refgray}{65.00} & \textcolor{refgray}{62.08} & \textcolor{refgray}{42.42} & \textcolor{refgray}{60.29} & \textcolor{refgray}{54.21} & \textcolor{refgray}{69.0} & \textcolor{refgray}{96.0} \\
OPD \citep{agarwal2024onpolicy} & 61.25 & 57.29 & 62.08 & 38.07 & 54.67 & 44.36 & 50.5 & 78.0 \\
Cal-OPD \citep{he2026calibrating} & 62.71 & 61.25 & 57.29 & 36.93 & 54.55 & 46.03 & 54.8 & 86.7 \\
\cellcolor{oursbg}\textbf{\method (ours)} & \cellcolor{oursbg}74.58 & \cellcolor{oursbg}64.17 & \cellcolor{oursbg}62.92 & \cellcolor{oursbg}42.05 & \cellcolor{oursbg}60.93 & \cellcolor{oursbg}51.13 & \cellcolor{oursbg}59.7 & \cellcolor{oursbg}91.1 \\
\bottomrule
\end{tabular}

%% file: tables/tab_delta.tex
\renewcommand{\arraystretch}{1.0}
\begin{tabular}{lcc cc}
\toprule
& \multicolumn{2}{c}{\textbf{4B-Thinking $\rightarrow$ 1.7B}} & \multicolumn{2}{c}{\textbf{30B-A3B-Thinking $\rightarrow$ 4B}} \\
\cmidrule(lr){2-3}\cmidrule(l){4-5}
\textbf{Method} & To initial student & To teacher & To initial student & To teacher \\
\midrule
Initial student & -- & 0.182 & -- & 0.202 \\
\midrule
OPD \citep{agarwal2024onpolicy} & 0.149 & 0.109 & 0.194 & 0.100 \\
TA-OPD \citep{wang2026teachability} & 0.135 & 0.111 & 0.188 & 0.094 \\
Lightning OPD 2.0 \citep{wu2026lightning2} & 0.141 & 0.104 & -- & -- \\
ExOPD \citep{yang2026learning} & 0.167 & 0.125 & 0.208 & 0.130 \\
EOPD \citep{jin2026entropy} & 0.137 & 0.105 & 0.188 & 0.097 \\
Uni-OPD \citep{hou2026uniopd} & 0.142 & 0.116 & 0.188 & 0.111 \\
Privileged-OPD \citep{kaur2026rethinking} & 0.158 & 0.119 & 0.194 & 0.118 \\
Cal-OPD \citep{he2026calibrating} & 0.152 & 0.124 & 0.185 & 0.121 \\
\cellcolor{oursbg}\method (ours) & \cellcolor{oursbg}0.146 & \cellcolor{oursbg}0.146 & \cellcolor{oursbg}0.136 & \cellcolor{oursbg}0.178 \\
\bottomrule
\end{tabular}

%% file: tables/tab_plugin.tex
\renewcommand{\arraystretch}{1.0}
\begin{tabular}{l*{7}{c}cc}
\toprule
& \multicolumn{7}{c}{\textbf{Accuracy (avg@16, \%)} $\uparrow$} & \multicolumn{2}{c}{\textbf{Wording}} \\
\cmidrule(lr){2-8}\cmidrule(l){9-10}
\textbf{Method} & MATH-500 & AIME24 & AIME25 & AMC23 & AIME26 & HMMT26 & \textbf{Avg.} & \emph{Ther.} & \emph{But} \\
\midrule
TA-OPD \citep{wang2026teachability} & 89.86 & 36.88 & 30.21 & 78.44 & 28.54 & 20.45 & 47.40 & 1.74 & 6.32 \\
\quad + Style-Matched Direction & 90.75 & 40.00 & 31.46 & 79.06 & 35.83 & 19.89 & 49.50\dup{+2.1} & 6.67 & 7.69 \\
\midrule
ExOPD \citep{yang2026learning} & 87.46 & 29.58 & 26.46 & 69.53 & 20.42 & 16.86 & 41.72 & 1.48 & 4.57 \\
\quad + Style-Matched Direction & 89.42 & 33.12 & 29.38 & 76.56 & 30.83 & 18.75 & 46.35\dup{+4.6} & 6.35 & 5.44 \\
\midrule
EOPD \citep{jin2026entropy} & 90.06 & 36.88 & 34.38 & 78.44 & 30.83 & 21.02 & 48.60 & 1.92 & 6.08 \\
\quad + Style-Matched Direction & 90.91 & 41.04 & 32.71 & 80.16 & 36.67 & 21.02 & 50.42\dup{+1.8} & 7.09 & 8.41 \\
\midrule
Uni-OPD \citep{hou2026uniopd} & 89.38 & 33.12 & 31.04 & 77.81 & 26.46 & 21.59 & 46.57 & 1.90 & 5.96 \\
\quad + Style-Matched Direction & 90.66 & 37.08 & 31.87 & 79.53 & 34.38 & 20.08 & 48.93\dup{+2.4} & 7.12 & 7.62 \\
\midrule
Privileged-OPD \citep{kaur2026rethinking} & 90.18 & 40.21 & 32.08 & 81.56 & 30.83 & 22.92 & 49.63 & 1.59 & 7.14 \\
\quad + Style-Matched Direction & 89.88 & 42.92 & 33.75 & 78.75 & 33.12 & 23.86 & 50.38\dup{+0.8} & 4.67 & 8.15 \\
\midrule
Cal-OPD \citep{he2026calibrating} & 89.94 & 39.58 & 31.46 & 79.06 & 28.54 & 24.43 & 48.84 & 2.03 & 7.94 \\
\cellcolor{oursbg}\textbf{\method (ours)} & \cellcolor{oursbg}90.59 & \cellcolor{oursbg}40.83 & \cellcolor{oursbg}33.54 & \cellcolor{oursbg}84.53 & \cellcolor{oursbg}33.33 & \cellcolor{oursbg}25.00 & \cellcolor{oursbg}51.30\dup{+2.5} & \cellcolor{oursbg}6.99 & \cellcolor{oursbg}9.15 \\
\bottomrule
\end{tabular}